\documentclass[a4paper,fleqn]{cas-dc}

\usepackage[authoryear]{natbib}
\usepackage{amsmath,amssymb}
\usepackage{threeparttable}
\usepackage{array}
\usepackage{times}

\def\tsc#1{\csdef{#1}{\textsc{\lowercase{#1}}\xspace}}
\tsc{WGM}
\tsc{QE}

\begin{document}
\let\WriteBookmarks\relax
\def\floatpagepagefraction{1}
\def\textpagefraction{.001}

\shorttitle{Learning spatiotemporal preferences from online travelogues for tourist itinerary planning}
\shortauthors{X. Yang et al.}

\title [mode = title]{Learning spatiotemporal preferences from online travelogues for tourist itinerary planning}

\ifdefined\iflatexml
  \author{Xinxi Yang}
  \affiliation{The Hong Kong University of Science and Technology (Guangzhou), Guangzhou, China}
  \ead{xyang593@connect.hkust-gz.edu.cn}

  \author{Lei Qin}
  \affiliation{The University of Hong Kong, Hong Kong SAR, China}
  \ead{qinlei@hku.hk}

  \author{Yamin Wang}
  \affiliation{The University of Hong Kong, Hong Kong SAR, China}
  \ead{yamin.wang@connect.hku.hk}

  \author{Chengxiang Peng}
  \affiliation{The University of Hong Kong, Hong Kong SAR, China}
  \ead{pengcx@hku.hk}

  \author{Zhicong Fan}
  \affiliation{Highyun InfoTech Limited, Guangzhou, China}
  \ead{fan.zhicong@highyun.net}

  \author{Hill Lian}
  \affiliation{Highyun InfoTech Limited, Guangzhou, China}
  \ead{lian.hill@highyun.net}

  \author{Zhan Zhao\textsuperscript{*}}
  \affiliation{The University of Hong Kong, Hong Kong SAR, China (\textsuperscript{*}Corresponding author)}
  \ead{zhanzhao@hku.hk}
\else
\author[1]{Xinxi Yang}
\ead{xyang593@connect.hkust-gz.edu.cn}

\author[2]{Lei Qin}
\ead{qinlei@hku.hk}

\author[2]{Yamin Wang}
\ead{yamin.wang@connect.hku.hk}

\author[2]{Chengxiang Peng}
\ead{pengcx@hku.hk}

\author[3]{Zhicong Fan}
\ead{fan.zhicong@highyun.net}

\author[3]{Hill Lian}
\ead{lian.hill@highyun.net}

\author[2]{Zhan Zhao}
\cormark[1]
\ead{zhanzhao@hku.hk}

\affiliation[1]{organization={The Hong Kong University of Science and Technology (Guangzhou)},
  city={Guangzhou}, country={China}}
\affiliation[2]{organization={The University of Hong Kong},
  city={Hong Kong SAR}, country={China}}
\affiliation[3]{organization={Highyun InfoTech Limited},
  city={Guangzhou}, country={China}}
\cortext[1]{Corresponding author.}
\fi

\begin{abstract}
Tourist itinerary planning involves selecting points of interest (POIs) and organizing them into coherent routes within a limited time budget. Although individual POI preferences have been widely studied, how tourists organize visits into spatially coherent routes remains less understood, partly due to limited data availability. Existing studies also tend to focus on single-day itineraries, overlooking dependencies across days. To address these gaps, this study develops a framework that uses large language models (LLMs) to extract multi-day itineraries from online travelogues and a spatially aware maximum entropy inverse reinforcement learning (SA-MEIRL) model to learn spatiotemporal preferences and generate itineraries. The model incorporates route morphology features to capture the trade-off between POI preferences and route organization. Applied to Rednote travelogues from the Guangdong-Hong Kong-Macao Greater Bay Area, SA-MEIRL achieves a POI-F1 score comparable to that of the best-performing baseline and the lowest deviations in turning angle, path length, and total travel time among the five models. When POI and route preferences favor different candidates, POI-oriented choices predominate early in the day, while route-oriented choices become more common as the day progresses. Single-day itineraries favor proximity to the trip origin, whereas multi-day itineraries allow greater movement away from the origin while imposing stronger constraints on further spatial expansion and dispersion. These findings provide a behavioral basis for incorporating evolving route characteristics and multi-day context into tourist itinerary recommendation.
\end{abstract}



\renewcommand{\printorcid}{}
\maketitle

\section{Introduction}\label{sec:introduction}

For tourists, itinerary planning involves not only deciding which Points of Interest (POIs) to visit, but also organizing a collection of POIs into a feasible visit sequence (i.e., a route) given a limited travel schedule \citep{basuroy2011interactive}. A POI that is attractive on its own may not necessarily fit well into a route, since visiting it may require a substantial detour or leave insufficient time for other POIs on the route. Itinerary planning therefore involves two closely related decisions: whether a POI is worth visiting and whether it is suitable for the current route. Understanding how tourists balance these two considerations is important for explaining how real-world itineraries are formed, but it requires detailed records of actual tourist itineraries, which are traditionally difficult to obtain on a large scale. However, with the increasing popularity of social media platforms, more people have begun to document their travel experiences as publicly accessible travelogues \citep{zheng2026dataset}, providing a new open data source for observing and analyzing detailed travel preferences and choices at scale \citep{xiang2010role}.

Existing research has approached tourist itinerary planning from several perspectives. Optimization-based methods are typically designed to find the optimal routes under predefined objectives and constraints \citep{zheng2020navigating}; data-driven methods can learn tourist interests and visitation patterns from observed travel records \citep{cai2018itinerary,chen2020personalized}; and more recent learning-based methods often formulate itinerary planning as a sequential decision problem with learnable behavioral patterns \citep{chen2023multiobjective}. These studies have substantially improved POI recommendation, visit-order prediction, and itinerary feasibility analysis, but their primary focus remains on which POI to visit. In comparison, less attention has been paid to learning how tourists balance preferences for individual POIs and those for spatiotemporal coherence at the route level, and how this trade-off changes across different stages of an itinerary. In addition, real-world trips often span several days, and thus it is also important to understand how daily routes are organized within the overall multi-day itinerary structure. This is a problem that has been largely overlooked in the literature, partly due to the limited availability of relevant data sources.

To address these research gaps, this study develops an integrated analytical framework, mainly consisting of two modules. First, Large Language Models (LLMs) are used to extract real-world multi-day tourist itineraries from widely available online travelogue data, which can then be enriched with spatial, temporal and semantic features from a local POI database. Second, building on this enriched dataset, a spatially-aware maximum entropy inverse reinforcement learning (SA-MEIRL) model is introduced to learn travel preferences and generate itinerary recommendations. Specifically, the model uses daily routes as the basic unit of analysis while retaining the context of the whole multi-day itinerary. To decide which POI to visit next, we consider not only the value of a POI itself but also the structural state of the current route; the latter can be characterized using various features on \textit{route morphology} \citep{tang2025routekg}, including directional change, spatial extent, and continuity, as well as cross-day relationships and itinerary progression. 
Therefore, the proposed framework captures tourist preferences for both individual POIs and spatiotemporal route organization, with the recovered reward function revealing the context-dependent trade-off between the two. Using the Guangdong--Hong Kong--Macao Greater Bay Area as the study area and \textit{Rednote} as the social media platform for travelogue data, the results show that the proposed framework can efficiently extract real-world travel itineraries at scale and outperform other baseline models in terms of POI F1 and route similarity, demonstrating the effectiveness of the framework.

Overall, this study makes three main contributions. First, we develop an LLM-based data pipeline to extract and enrich real-world tourist itineraries based on openly available online travelogue data, preserving both within-day visit order and multi-day trip context while integrating spatial, temporal and semantic POI attributes. The resulting itinerary data provides a behavioral basis for analyzing multi-day itinerary organization from observed travel behavior. Second, we propose a spatially-aware inverse reinforcement learning model, which incorporates route morphology and multi-day context into maximum entropy inverse reinforcement learning, extending itinerary models to consider the preferences for both individual POIs and spatiotemporal route organization. Third, through model inference and choice analysis, we show how these preferences vary across itinerary contexts; trips of different durations exhibit distinct spatiotemporal preferences, while increasing itinerary progress and elapsed time gradually shift tourist choices from POI-oriented to route-oriented.

\section{Literature Review}\label{sec:literature-review}

\subsection{Itinerary Planning Methods}\label{subsec:existing-methods-for-recommending-itinerary}

Early studies on tourist itinerary planning often formulated the task of selecting and organizing multiple POIs into a coherent route as the Tourist Trip Design Problem (TTDP), which is commonly regarded as an extension of the Orienteering Problem (OP) to tourism applications \citep{golden1987orienteering,vansteenwegen2007mobile}. These methods usually assign values to candidate POIs and then determine which places to visit and in what order under constraints such as travel time and travel cost. Exact methods, heuristic and metaheuristic algorithms have been widely used to solve such problems \citep{ruizmeza2022systematic,lim2019tour,gavalas2014mobile}. As itinerary planning research has moved toward more realistic travel settings, additional constraints such as time windows and mandatory POIs have been incorporated into the planning process \citep{souffriau2010tourist,taylor2018travel}. External conditions such as weather, congestion, and opening hours have also been considered in itinerary planning \citep{vansteenwegen2011city}. These approaches are effective for generating feasible itineraries under specified objectives. However, the values assigned to POIs and the importance of different factors are usually predefined, making it difficult to determine whether these settings reflect the actual preferences of tourists in the real world.

As social media platforms and location-based services have accumulated increasing amounts of data on tourist travel behavior, researchers have begun to use observed travel records directly for itinerary recommendation. \citet{cai2018itinerary} reconstructed tourist visit sequences from geo-tagged photos and used their spatial, temporal, and semantic relationships to generate itineraries. \citet{chen2020personalized} combined POI content with users' historical visit records to estimate their interests in different places, while also considering stay duration for itinerary planning. TripBuilder similarly reconstructed tourist trajectories from crowd-sourced geo-tagged photos and used them to generate sightseeing itineraries under a time budget \citep{brilhante2014tripbuilder}. These studies have shifted tourist itinerary recommendation from relying on predefined preferences toward learning preferences from observed travel behavior. They enable models to identify tourists' interests in different POIs, as well as recurring visit sequences and transition patterns between POIs from historical trajectories. However, learning POI visitation preferences and sequential relationships does not necessarily mean that models adequately capture the overall spatial organization of complete itineraries. This is particularly important in multi-day travel scenarios, where itinerary planning involves not only selecting POIs and determining their visit order, but also organizing visits across different days into a spatially coherent and well-coordinated itinerary. How historical visit patterns can be integrated with the overall spatial organization of multi-day itineraries therefore remains an area for further investigation.

More recent studies have explicitly considered dependencies between successive decisions in an itinerary. \citet{chen2023multiobjective} formulated personalized itinerary recommendation as a Markov Decision Process (MDP), where subsequent POIs are selected according to the current state and the recommendation policy is guided by predefined multi-objective rewards. Monte Carlo Tree Search methods have been used to explore alternative future visit sequences to identify suitable routes within a large candidate space \citep{halder2022efficient}. Related studies have also extended itinerary planning to multi-day trips by considering how POI visits are organized across different days \citep{xu2024selection}. An important advance of these approaches is that the next POI is selected in relation to the current state and the existing route. However, the rewards, objectives, or search criteria used to evaluate what constitutes a better choice still need to be specified in advance. As a result, these models can learn how to generate itineraries under predefined criteria, but they provide less direct evidence about the planning criteria tourists actually follow and the relative importance of those criteria.

Overall, itinerary planning studies have gradually moved from trip design optimization under predefined objectives toward methods that leverage observed travel data and learn sequential decision dynamics. A remaining research gap is how to identify, from observed itineraries, the way tourists balance POI-level and route-level preferences, and how this balance changes with the itinerary context.

\subsection{Itinerary Evaluation Methods}\label{subsec:evaluation-of-itinerary-generation}

Existing itinerary recommendation methods are usually evaluated based on whether the generated itinerary contains POIs that tourists actually visited. Precision, Recall, and F1-score are among commonly used metrics that can quantify the overlap between recommended and observed POIs, thus assessing how well a model recovers actual travel behavior \citep{halder2022efficient,chen2023multiobjective,chen2020personalized,halder2024survey}. For optimization-based methods, evaluation also commonly considers whether the generated itinerary satisfies a given time budget or other planning constraints \citep{ruizmeza2022systematic}. These measures mainly examine whether appropriate POIs are included and whether the itinerary can be completed under the specified conditions.

Comparing POI sets alone cannot distinguish between itineraries that contain the same places but visit them in different orders. Some studies therefore introduce order-sensitive evaluation measures. \citet{chen2016learning} proposed pairs-F1, which compares the relative visiting order of POI pairs in observed and recommended trajectories and captures agreement in both POI selection and visit order. Later, \citet{chen2023dynamicpoi} noted that relative order alone might overlook relationships between consecutive visits and further evaluated recommended visit sequences using adjacent POI pairs. Therefore, these measures extend itinerary evaluation methods from solely relying on POI sets to further considering visit sequences. However, similar visit order does not necessarily imply similar route organization. Two itineraries may follow a comparable sequence while still differing substantially in their overall spatiotemporal structure.

Studies on tourist mobility provide another perspective on this issue. \citet{lew2006modeling} showed that tourist movements within a destination can form different territorial and linear spatial patterns, which are jointly shaped by tourist characteristics and destination structure. \citet{mckercher2008movement} further identified clear variation in mobility patterns even among tourists visiting the same destination. \citet{caldeira2020spatiotemporal} examined tourist behavior from a joint spatial and temporal perspective, showing that travel trajectories contain information not only about which places are visited and in what order, but also about how those visits are organized over the course of a trip. Route morphology and temporal arrangement can therefore be used to capture behavioral characteristics that typical POI overlap and visit sequence metrics do not fully represent.

The main research gap in existing itinerary evaluation methods is that POI content and visit order have received substantial attention, while the correspondence between generated and observed itineraries in their spatiotemporal organization has been evaluated less systematically. For multi-day itineraries, it is also necessary to evaluate how the whole trip is organized across different days.

\begin{figure*}[t]
  \centering
  \includegraphics[width=0.92\textwidth]{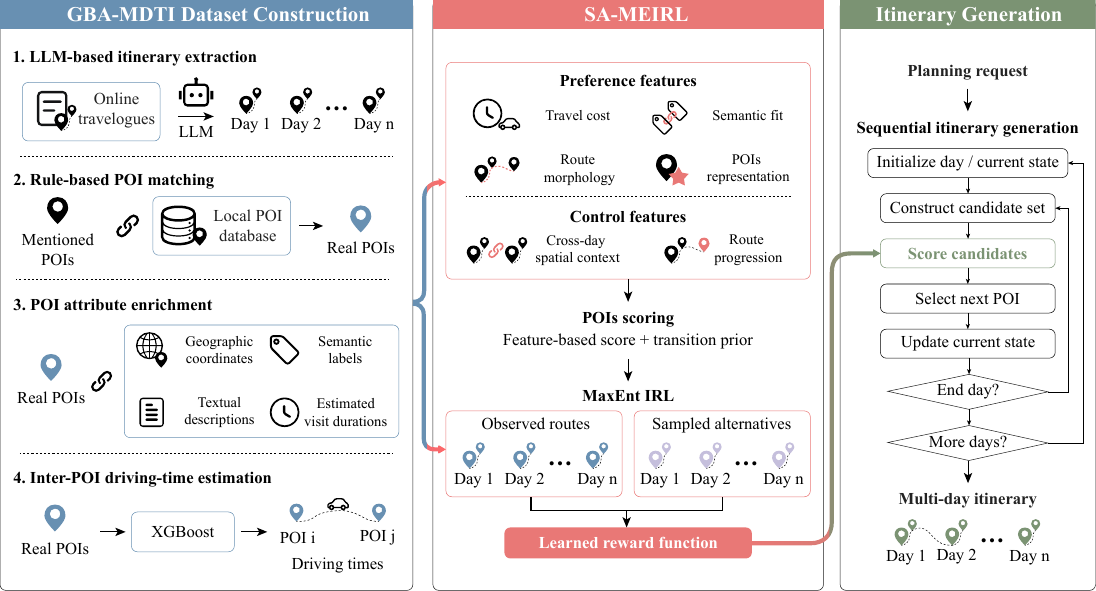}
  \caption{Workflow of GBA-MDTI dataset construction and multi-day itinerary generation using SA-MEIRL}\label{fig:workflow}
\end{figure*}

\section{Methodology}\label{sec:methodology}

Figure~\ref{fig:workflow} presents the overall research framework. First, LLMs are used to extract multi-day tourist itineraries from online travelogues, which are then enriched with spatial, temporal and semantic information from a local POI database. Daily routes are used as the unit of analysis while retaining their multi-day trip context. Based on these observed routes, SA-MEIRL learns implicit travel preferences for individual POIs, daily route organization, and cross-day dependencies, which can then be used to generate new multi-day itineraries. The following sections introduce the problem formulation, LLM-based itinerary dataset construction, the SA-MEIRL model design, and the feature selection and route generation process.
Table~\ref{tab:notation} summarizes the main notation used in the methodology.

\begin{table}[t]
\caption{Key notation used in the methodology}\label{tab:notation}
\centering
\footnotesize
\begin{tabular}{@{}p{0.28\columnwidth}p{0.64\columnwidth}@{}}
\toprule
\textbf{Symbol} & \textbf{Meaning} \\
\midrule
$\boldsymbol{\Upsilon}_m^*$ & Observed multi-day itinerary of trip $m$. \\
$y_{m,d}^*,\, y_{m,d}$ & Observed and candidate day-level routes on day $d$. \\
$u_{m,d,t}$ & POI visited at step $t$; $u_{m,d,0}$ is the initial POI of the day. \\
$T_{m,d}$ & Terminal POI index of route $y_{m,d}$. \\
$s_{m,d,t}$ & Route state before selecting the next POI. \\
$H_{m,d}$ & Multi-day trip context associated with day $d$. \\
$S_{\theta}(y)$ & Sequence-level route score. \\
$\eta_{\theta}(s,a)$ & Action score for selecting candidate POI $a$ under state $s$. \\
$\mathcal{N}_{m,d}$ & Sampled negative-route set for observed route $y_{m,d}^*$. \\
$\mathcal{C}(s_{m,d,t})$ & Candidate POI set under state $s_{m,d,t}$. \\
$\widetilde{M}(a\mid u_{m,d,t})$ & Smoothed first-order POI transition prior. \\
$f_p(s,a),\,f_c(s,a)$ & Preference and control feature vectors for candidate POI $a$. \\
\bottomrule
\end{tabular}
\end{table}

\subsection{Problem Definition}\label{subsec:problem-definition}

This study formulates itinerary planning as a context-aware sequential route construction problem. The model starts from an initial POI and selects subsequent POIs step by step. At each step, it considers both the route already formed within the current day and the position of that route within the complete multi-day trip. Because the scoring criteria behind observed tourist choices are not directly recorded, we use inverse reinforcement learning (IRL) to recover these implicit preferences from observed itineraries \citep{ng2000algorithms,abbeel2004apprenticeship}.

For the $m$-th multi-day trip, the complete itinerary consists of $D_m$ consecutive daily routes, with the route on day $d$ denoted by $y_{m,d}$. Each daily route is an ordered sequence of POIs. Let $u_{m,d,0}$ denote the initial POI of the day, and $u_{m,d,t}$ the POI visited at step $t$. Daily routes serve as the basic units for preference learning and itinerary generation, while information about the overall multi-day itinerary is retained.

At step $t$, the next-POI decision depends on the current location, the partial route already formed, and the multi-day trip context. The route state is therefore defined as
\begin{equation}
s_{m,d,t}
=
\Phi\left(
u_{m,d,0},
\ldots,
u_{m,d,t};
H_{m,d}
\right),
\label{eq:state}
\end{equation}
where $H_{m,d}$ denotes the multi-day itinerary context associated with day $d$ of trip $m$. It includes the position of the current day within the trip, the total trip duration, previous visits, accumulated time, and information about the route formed so far. This state representation links each POI decision to both the current daily route and the broader multi-day itinerary.

\subsection{Itinerary Dataset Construction}\label{sec:dataset-construction}
We develop a four-stage data pipeline to extract real-world multi-day tourist itineraries from user-generated travelogues posted on social media. As illustrated in Figure~\ref{fig:workflow}, the pipeline comprises (1) LLM-based itinerary extraction, (2) rule-based POI matching, (3) POI attribute enrichment, and (4) inter-POI travel time estimation.

In the first stage, we use an LLM to extract multi-day visit sequences from online travelogues and transform them into structured daily routes. Online travelogues typically describe visited POIs, visit order, and trip duration through personal narratives that vary considerably in wording and organization. The ability of LLMs to interpret such varied descriptions makes them well suited to this task. Each LLM request combines the original travelogue with a purpose-designed extraction prompt, as illustrated in Figure~\ref{fig:prompt}. The prompt comprises a role and task description, input fields, eight task requirements, and an example JSON output. The input fields include the travelogue title and body, a source identifier, and metadata describing the author and user interactions. The identifier links the extracted POI records to their source travelogue, while the author and interaction metadata are preserved for source tracing and subsequent record management. The eight task requirements specify how to determine itinerary days, identify and order POI mentions, maintain consistent record indices, handle multiple routes within one travelogue, and reject content without a clear sequential itinerary. Finally, the output example defines the expected JSON structure and guides the LLM to produce consistently formatted, machine-readable records.

\begin{figure*}[t]
  \centering
  \includegraphics[width=0.92\textwidth]{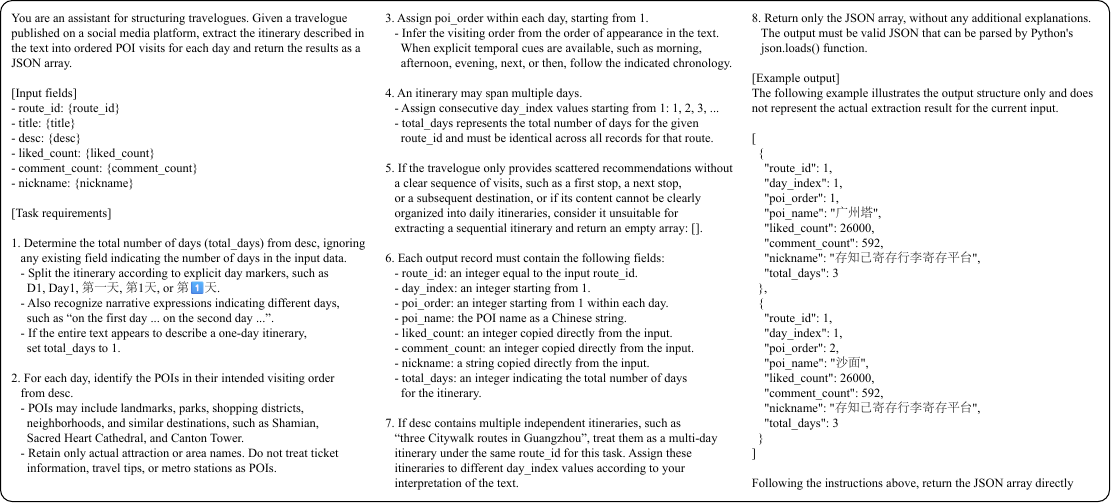}
  \caption{Prompt for LLM travelogue extraction}\label{fig:prompt}
\end{figure*}

Travelogues commonly refer to POIs by name without providing standardized geographic information or other POI attributes. Moreover, the same place may be referred to through abbreviations, aliases, or non-standard expressions. In the second stage, we therefore link extracted POI mentions to entries in a local POI database using a rule-based matching procedure. We first normalize the extracted POI names and database names by removing whitespace, parenthetical content, and selected non-standard symbols. We then retrieve candidate entries through fuzzy string matching, which measures textual similarity between the normalized names to accommodate naming variations. Candidate scores are adjusted using spatial consistency rules, considering the predominant city of previously matched visits, where available, and the distance from the preceding matched POI within the daily route. These rules allow visits across adjacent cities while penalizing geographically inconsistent matches. The candidate with the highest adjusted score is accepted if it meets the acceptance threshold. Otherwise, the POI mention remains unmatched. Each accepted match links the extracted POI mention to a unique database identifier for subsequent attribute enrichment.

In the third stage, each matched POI is enriched with geographic coordinates, semantic labels, textual descriptions, and estimated visit duration retrieved from the local database. In particular, geographic coordinates provide explicit spatial information that is generally absent from the original travelogues. Combined with the extracted visit sequences, they enable the construction of route morphology features for subsequent spatially-aware preference learning.

Finally, in the fourth stage, we supplement the itinerary records with estimated inter-POI travel times. Although online map services provide context-dependent travel times across transportation modes and time of travel, querying all ordered POI pairs within all contexts would be overly time-consuming when the candidate POI set is large. We therefore train a separate machine learning model using reference travel times obtained for a subset of POI pairs and selected travel contexts, before applying it to estimate travel times for the remaining candidate pairs and contexts. These estimates are combined with POI visit durations to calculate daily route durations and assess temporal feasibility. The specific model implementation and evaluation are described in Appendix~\ref{app:xgboost}.

\subsection{SA-MEIRL Model Design}
\label{subsec:maximum-entropy-inverse-reinforcement-learning}

To learn tourist preferences for multi-day itineraries, this study adopts an IRL model based on maximum entropy inverse reinforcement learning (MaxEnt IRL) \citep{ziebart2008maximum}. For a given study area, the number of observed itineraries can be limited relative to the large candidate POI space, which provides relatively sparse supervision for a deep learning model \citep{zhao2023deep,liang2026analyzing}. In such data-sparse scenarios, a linear additive reward function with explicit feature representation is generally more robust and makes the learned travel preferences easier to interpret. We therefore introduce SA-MEIRL, which incorporates route morphology and multi-day context into sequence-level preference learning.

To capture route preferences across consecutive decisions, SA-MEIRL accumulates the scores of successive POI choices into a sequence-level score for the complete daily route. For a candidate route $y_{m,d}$, the route score is defined as
\begin{equation}
S_{\theta}(y_{m,d})
=
\sum_{t=0}^{T_{m,d}-1}
\eta_{\theta}
\left(
s_{m,d,t},
u_{m,d,t+1}
\right)
+
\eta_{\theta}^{\mathrm{term}}
\left(
s_{m,d,T_{m,d}}
\right),
\label{eq:route-score}
\end{equation}
where $\eta_{\theta}(s_{m,d,t},u_{m,d,t+1})$ is the action score for selecting the next POI under the current state, while $\eta_{\theta}^{\mathrm{term}}$ is the completion score at the final state with a complete route. The overall route score therefore depends on both the sequence of POI choices and the final complete state.

Under the maximum entropy formulation, routes with higher scores receive higher relative probabilities. Direct normalization would require enumeration of all feasible routes with the same initial POI and multi-day context. This is not practical because the route space contains a large number of POI combinations and possible stopping points. We therefore approximate the full route space using sampled alternative routes.

For each observed route $y_{m,d}^*$, the model constructs a negative route set $\mathcal{N}_{m,d}$. Alternative routes are generated using greedy roll-out, top-$k$ sampling, random sampling, and local sequence perturbation. The route-level training objective is then defined as
\begin{equation}
\mathcal{L}_{\mathrm{route}}^{(m,d)}
=
-\log
\frac{
\exp\left(S_{\theta}(y_{m,d}^*)\right)
}{
\exp\left(S_{\theta}(y_{m,d}^*)\right)
+
\sum_{\tilde{y}\in\mathcal{N}_{m,d}}
\exp\left(S_{\theta}(\tilde{y})\right)
}.
\label{eq:route-loss}
\end{equation}

This objective increases the relative score of the observed route compared with sampled alternatives. The model therefore learns sequence-level differences between observed tourist routes and other candidate routes. The action scores used in this objective are determined by the features described in the next section.

\subsection{Feature Design and Route Generation}\label{subsec:feature-design}

Each POI decision involves two related questions: whether a candidate POI is worth visiting and whether it is suitable at the current stage of the itinerary. To represent these two aspects, the action features are divided into \textit{preference features} and \textit{control features} in Table~\ref{tab:feature-groups}. Preference features describe a candidate’s value and how adding it would change the route. Control features capture the stage of the daily route and the broader multi-day context. For example, a time-consuming visit may become less suitable as the day draws to a close.

\begin{table*}[t]
\centering
\caption{Feature groups used in SA-MEIRL}
\label{tab:feature-groups}
\small
\begin{tabular}{@{}p{0.15\textwidth}p{0.20\textwidth}p{0.57\textwidth}@{}}
\toprule
\textbf{Feature block} & \textbf{Feature group} & \textbf{Role} \\
\midrule
Preference
& Travel cost
& Describes the time and movement cost required to visit a candidate POI. \\

Preference
& Semantic fit
& Measures the relation between the candidate POI, the current visit context, and the broader trip theme. \\

Preference
& Route morphology
& Describes how adding the candidate changes the direction, movement scale, and spatial extent of the route. \\

Preference
& POI representation
& Provides additional information about POI category and textual content. \\

Control
& Cross-day spatial context
& Describes the relation between the candidate POI and activity areas visited on previous days. \\

Control
& Route progression
& Measures whether the candidate POI is suitable for the current route stage and remaining time budget. \\
\bottomrule
\end{tabular}
\end{table*}

Let $f_p(s,a)$ denote the preference feature vector and $f_c(s,a)$ the control feature vector. 
The two vectors together produce a state-dependent candidate score $r_{\theta}(s_{m,d,t},a)$. Tourist trajectories also contain local transition regularities, since some POIs are frequently visited consecutively. To preserve this information, we add a smoothed first-order Markov transition prior to the feature-based score. The final action score is
\begin{equation}
\eta_{\theta}
\left(
s_{m,d,t},
a
\right)
=
r_{\theta}
\left(
s_{m,d,t},
a
\right)
+
\rho
\log
\widetilde{M}
\left(
a\mid u_{m,d,t}
\right).
\label{eq:action-score}
\end{equation}
where $\widetilde{M}(a\mid u_{m,d,t})$ is the smoothed first-order transition prior from the current POI $u_{m,d,t}$ to candidate POI $a$, and $\rho$ controls its contribution to the final action score. Smoothing avoids undefined values for transitions that are not observed in the training data. The transition term supplements local visit order patterns that may not be fully captured by explicit features.

During itinerary generation, the model first constructs a limited candidate set from first-order transitions observed in the training data, globally frequent POIs, and POIs located near the current position. At each step, POIs that have already been selected earlier in the itinerary generation process are excluded from the candidate set. This prevents repeated visits within and across days.  Restricting the candidate set reduces interference from irrelevant alternatives and provides a practical approximation of the options a tourist may consider at a given step.
The model then evaluates each candidate using Eq.~\eqref{eq:action-score} and adds the highest-scoring POI to the current route. The route state is updated after each choice and the same process is repeated for the next step.

Note that the route length is not fixed in advance. The model determines whether the current daily route should end based on route progression information, including elapsed time, the number of visits, and the route formed so far. In this way, SA-MEIRL jointly considers candidate POI value, route organization, and multi-day context throughout the sequential planning process.

\section{Results}\label{sec:experimental-results-and-analysis}

\subsection{Study Area}

The Guangdong--Hong Kong--Macao Greater Bay Area (GBA) is chosen as the study area, which consists of nine cities in Guangdong Province and two special administrative regions in South China, with a total area of 56,000 km$^2$. It is often considered the largest and most populated urban area in the world. Home to popular destinations such as Guangzhou, Shenzhen, Hong Kong and Macao, the GBA also attracts a large number of tourists, many of whom spend multiple days visiting more than one city in the region within a single trip. POIs in the area can be collected through map services such as \textit{Amap}\footnote{https://www.amap.com}. The study area and the spatial distribution of POIs are shown in Figure~\ref{fig:study-area}. 

\begin{figure*}[t]
  \centering
  \includegraphics[width=0.92\textwidth]{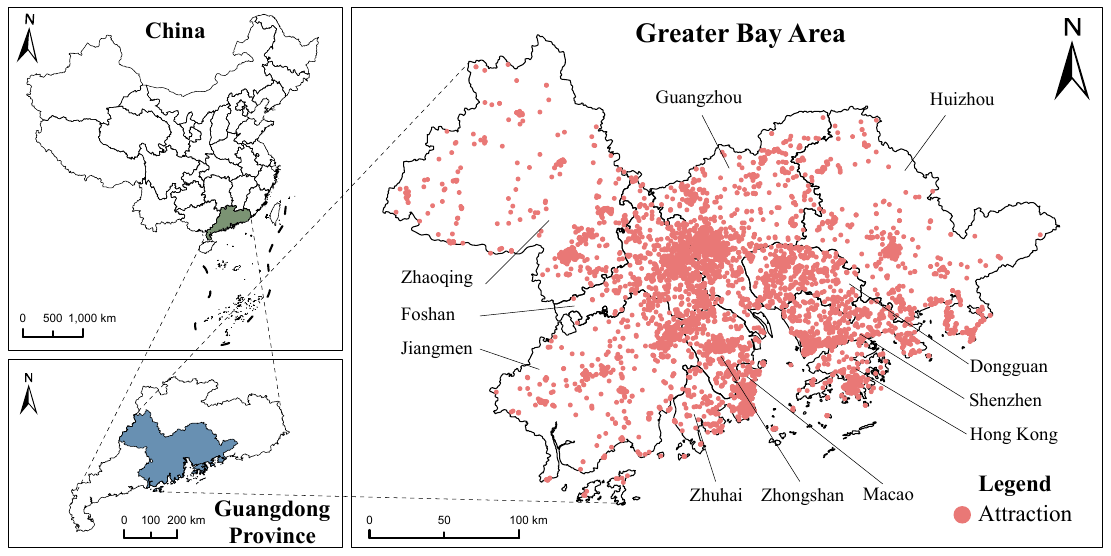}
  \caption{Study area and spatial distribution of POIs in the
  Guangdong--Hong Kong--Macao Greater Bay Area.}
  \label{fig:study-area}
\end{figure*}

\subsection{GBA-MDTI Dataset}
We construct the GBA-MDTI dataset to support the modeling and planning of multi-day tourist itineraries. The source travelogues are published on \textit{Rednote}, a popular social media platform in China to share and search for travel and tourism information \citep{wang2026event}. To collect these travelogues, we combine the names of cities in the study area with itinerary-related search terms, yielding queries such as "Guangzhou itinerary recommendations," "Guangzhou one-day trip," and "Guangzhou two-day trip". For each query, we sort the results by popularity and collect posts from approximately the first ten pages. After processing, a total of 3,392 preprocessed travelogues are used as input to the four-stage construction pipeline described in Section~3.2. Figure~\ref{fig:travelogue-structure} illustrates the extraction and POI matching process using an example travelogue.

Regarding the choice of LLMs, we use \textit{DeepSeek}\footnote{https://chat.deepseek.com/} with a temperature of 0.2 to extract structured itineraries from the travelogue titles and main text. The model identifies itinerary days and the ordered POI mentions within each day, returning the results in the JSON format specified by the extraction prompt. Daily routes extracted from the same travelogue share a common trip identifier, preserving their association with the corresponding multi-day itinerary. This process yields 1,794 trip records and 3,512 daily routes. Figure~\ref{fig:data-analysis}(a) shows the distribution of itinerary duration among these initially extracted records. One- and two-day itineraries account for approximately 74.4\% of the records, while three- and four-day itineraries are less common and those exceeding six days are rare.

Because LLM-generated outputs may contain hallucinations or inconsistencies with the source text \citep{ji2023survey}, we conduct a manual audit to assess the consistency of the extracted itineraries with the original travelogues. We randomly sample 317 travelogues from the 1,794 successfully extracted records. The sample size is determined using finite-population proportion estimation with a 95\% confidence level, a margin of error of five percentage points, and a conservative population proportion of 0.5 \citep{krejcie1970determining}. Each sampled travelogue is manually compared with all its extracted daily routes to check for (1) unsupported POI additions, (2) explicit day-assignment errors, (3) explicit visit-order errors, and (4) explicit errors in the number of itinerary days. Of the 317 audited travelogues, 316 pass all four checks, yielding a travelogue-level pass rate of 99.68\%. The remaining travelogue contains an explicit day-assignment error. This rate measures source-text consistency under the specified criteria rather than extraction completeness. Appendix~\ref{app:extraction-audit} details the audit criteria, decision rules, and correction procedure.

The extracted POI names are then normalized and matched to the local POI database using fuzzy string matching implemented with \textit{RapidFuzz}\footnote{https://github.com/rapidfuzz/RapidFuzz}, together with city and spatial consistency rules. POI matching and route-level quality filtering retain 1,198 trip records and 1,702 daily routes. Figure~\ref{fig:data-analysis}(b) shows the number of POIs per matched daily route. Approximately 80.6\% of these routes contain three to six POIs, with a median of four, while only 3.6\% contain more than nine POIs. Figure~\ref{fig:data-analysis}(c) summarizes the semantic labels and typical visit durations (assigned based on the POI database) of the matched POIs. Natural attractions, resorts, and parks are the most frequent label categories, alongside food-related, cultural, and religious destinations. The most common assigned visit duration is 0–1 hour. These attributes capture differences in destination type and time requirements, providing semantic and temporal context for subsequent preference learning.

The matched trips are divided into training, validation and test subsets with an 8:1:1 ratio, with all daily routes from the same trip assigned to the same subset. A final cleaning step removes daily routes with extreme travel distances or estimated total durations, using thresholds derived from the training distribution. As shown in Figure~\ref{fig:data-analysis}(d), the training, validation, and test sets include 1,231, 149, and 154 daily routes, respectively, corresponding to 960, 119, and 119 trips.

\begin{figure*}[t]
  \centering
  \includegraphics[width=0.92\textwidth]{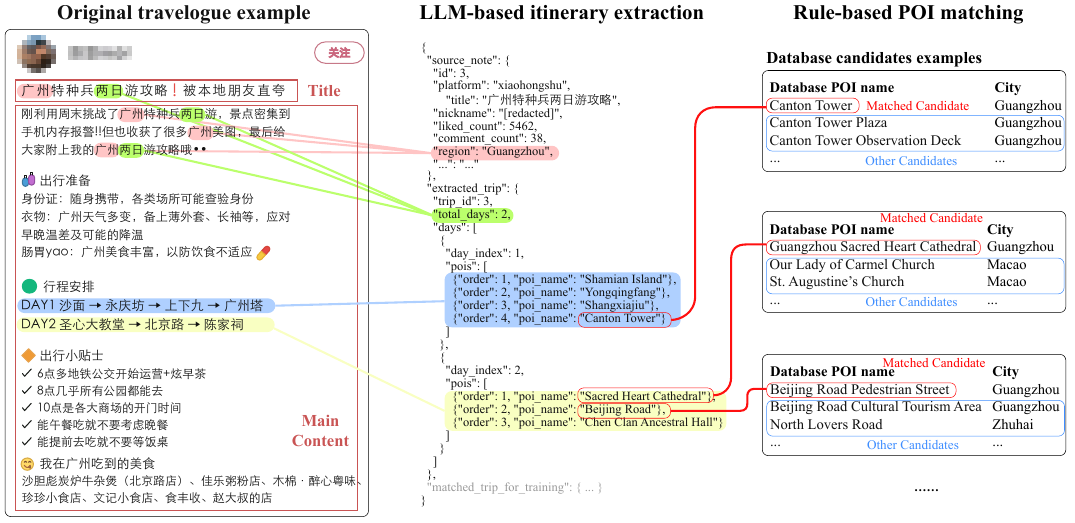}
  \caption{From a Rednote travelogue to a structured multi-day itinerary. The original travelogue is transformed into ordered day-level routes,The middle panel presents a grouped representation for illustration, organizing the extracted POI records by trip and day. The right panel shows examples of rule-based POI matching to entries in the local database.}
  \label{fig:travelogue-structure}
\end{figure*}

\begin{figure*}[t]
  \centering
  \includegraphics[width=0.92\textwidth]{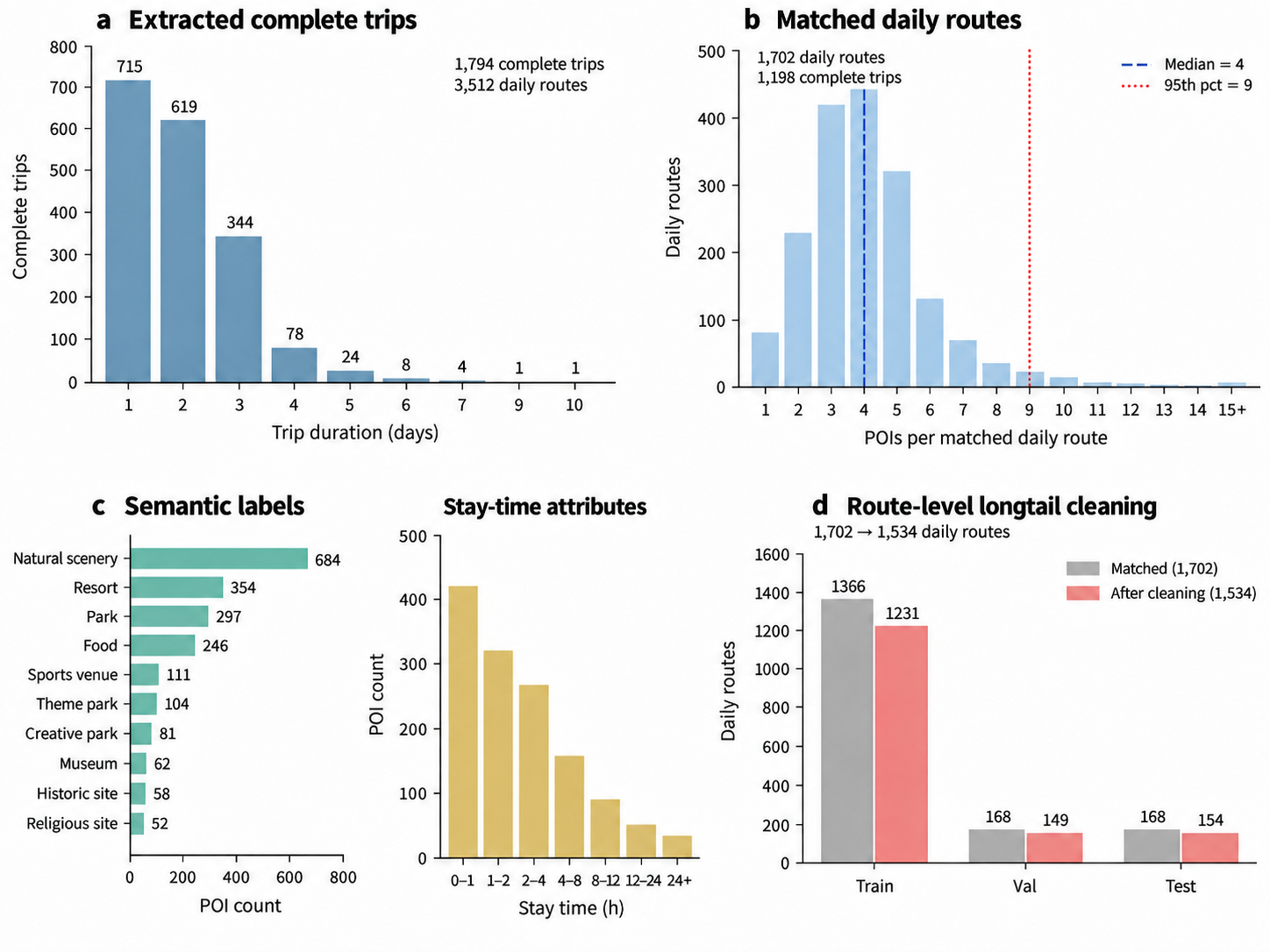}
  \caption{Dataset statistics and cleaning results:
  (a) extracted complete-trip duration distribution;
  (b) matched day-level route-length distribution;
  (c) POI semantic labels and stay-time attributes; and
  (d) sample sizes before and after route-level extreme value removal.}
  \label{fig:data-analysis}
\end{figure*}

\subsection{Experimental Setting}\label{subsec:experimental-setting}

To evaluate the overall performance of SA-MEIRL, we compare it with four baseline models that follow different generation strategies. \textit{Popularity} generates routes according to the global occurrence frequency of POIs in the training set and represents a strategy based on popular-POI priors. \textit{Nearest Neighbor} selects the candidate POI closest to the current location at each step and represents a local strategy based on spatial proximity. \textit{Markov-1} selects the next POI according to the first-order transition probability between adjacent POIs and captures local visit-transition patterns. Similar Markov-chain approaches have been used in mobility behavior and next-place prediction studies \citep{gambs2012next,zhao2018individual}. The gated recurrent unit (GRU) baseline predicts the next POI from the preceding visit sequence. Recurrent neural networks have been widely used for next-location prediction \citep{liu2016predicting}. Together, these baselines provide comparisons based on POI popularity, spatial proximity, local transitions, and sequence learning. 

We also adopt two SA-MEIRL training settings to examine heterogeneous patterns based on the trip duration. SA-MEIRL Pooled learns a shared preference structure from both single-day and multi-day samples. SA-MEIRL Single and SA-MEIRL Multi are trained separately on the corresponding single-day and multi-day subsets.

The evaluation considers both the POIs visited and the route organization. POI-F1 is the harmonic mean of precision and recall for the generated POI set relative to the observed set. Sequence edit similarity (Edit-Sim) measures how closely the generated sequence matches the observed sequence. Higher values indicate better agreement for both metrics. Angular deviation (Ang-Dev), path length deviation (Len-Dev), and total travel time deviation (Time-Dev) measure differences in turning angles, path length, and total travel time, respectively. Lower values indicate better agreement for these three metrics.

To interpret travel preferences captured in SA-MEIRL, we consider the process of deciding where to visit next as a dynamic discrete choice. For each decision, the model considers a set of candidate POIs based on the current state of the daily route and the overall structure of the itinerary. The POI actually visited in the observed itinerary is treated as the selected POI, while the remaining locations form the alternative candidate set. The effects of different features can be grouped into two analytical dimensions. \textit{POI preferences} summarize contributions related to the value of visiting a candidate POI, while the \textit{route preferences} summarize effects related to spatial and temporal organization at the route level.

When the selected POI is high on one dimension and low on the other, the decision reveals a direct trade-off between POI preferences and route preferences. Two continuous measures are also used to examine how this relationship changes as the itinerary progresses. The \textit{balance index} indicates whether the selected POI is more strongly shaped by POI preferences or route preferences. The \textit{relative route advantage} compares the selected POI with the other candidate POIs and measures whether its relative advantage comes more from route preferences than from POI preferences. Both measures are examined against \textit{route progress} and the \textit{elapsed-time ratio}. Route progress represents the completed proportion of the route, while the elapsed-time ratio is the accumulated time divided by the daily time budget.

\subsection{Model Performance Comparison}\label{subsec:performance-comparison}

\begin{table*}[t]
\caption{Performance comparison of different models}
\label{tab:performance}
\centering
\begin{threeparttable}
\footnotesize
\setlength{\tabcolsep}{3pt}
\renewcommand{\arraystretch}{1.15}
\begin{tabular*}{\textwidth}{@{\extracolsep{\fill}}lccccc@{}}
\toprule
Model & POI-F1 $\uparrow$ & Edit-Sim $\uparrow$ & Ang-Dev $\downarrow$ & Len-Dev $\downarrow$ & Time-Dev $\downarrow$ \\
\midrule
Markov-1 & \textbf{0.3185} & 0.1821 & 0.4541 & 0.6836 & 0.5382 \\
Popularity & 0.0527 & 0.0238 & 0.4910 & 0.8130 & 0.4319 \\
Nearest Neighbor & 0.1266 & 0.0644 & 0.5073 & 0.7652 & 0.6073 \\
GRU & $0.3053 \pm 0.0115$ & $\mathbf{0.1886 \pm 0.0086}$ & $0.4508 \pm 0.0091$ & $0.7290 \pm 0.0355$ & $0.5401 \pm 0.0168$ \\
SA-MEIRL & $0.3177 \pm 0.0022$ & $0.1781 \pm 0.0031$ & $\mathbf{0.4440 \pm 0.0039}$ & $\mathbf{0.6090 \pm 0.0054}$ & $\mathbf{0.3839 \pm 0.0136}$ \\
\bottomrule
\end{tabular*}
\begin{tablenotes}[flushleft]
\item \textit{Note.} POI-F1, Edit-Sim, Ang-Dev, Len-Dev, and Time-Dev denote the F1 score for POI set matching, sequence edit similarity, angular deviation, path length deviation, and total travel time deviation, respectively. Results for GRU and SA-MEIRL are reported as mean $\pm$ standard deviation across six random seeds (42--47). The remaining models were evaluated once. Bold values indicate the best performance for each metric.
\end{tablenotes}
\end{threeparttable}
\end{table*}

Table~\ref{tab:performance} compares SA-MEIRL with four baseline models in terms of POI selection, visit order, and the spatial and temporal organization of itineraries. For POI selection, Markov-1 and SA-MEIRL achieve similar POI-F1 scores of 0.3185 and 0.3177, respectively. Both outperform GRU, which achieves a score of 0.3053. Popularity and Nearest Neighbor obtain lower POI-F1 scores of 0.0527 and 0.1266, respectively. Popularity relies on global visit frequency and tends to recommend the same popular POIs across different travel contexts. Nearest Neighbor selects POIs primarily based on their distance from the tourist's current location. Their lower scores suggest that popularity and spatial proximity explain only part of tourists' POI choices. Previous visits and the current route state also influence the selection of subsequent POIs.

For visit order, GRU achieves the highest Edit-Sim at 0.1886, followed by Markov-1 at 0.1821 and SA-MEIRL at 0.1781. Markov-1 captures local visit patterns through transitions between consecutive POIs. GRU further uses information from multiple previous visits to learn more complex sequential dependencies among POIs. This may explain its advantage in sequence similarity. SA-MEIRL considers both the spatial configuration of the current route and itinerary progress when selecting POIs. Its sequence similarity remains close to that of the other two models.

In terms of spatial and temporal organization, SA-MEIRL achieves the lowest Ang-Dev, Len-Dev, and Time-Dev values of 0.4440, 0.6090, and 0.3839, respectively. Compared with Markov-1, these three deviations are reduced by 2.2\%, 10.9\%, and 28.7\%, respectively. The corresponding reductions compared with GRU are 1.5\%, 16.5\%, and 28.9\%. Angular deviations are relatively similar across the three models, while differences in path length and total travel time are more pronounced. As an itinerary progresses, each POI choice changes the spatial conditions for subsequent visits and adds travel and dwell time. SA-MEIRL evaluates candidate POIs based on the spatial configuration of the existing route, travel distance, and itinerary progress. This helps align subsequent visits with the spatial extent and time allocation of the current itinerary.

To further examine the role of route morphology features in itinerary generation, we remove these features from the POI selection reward function of SA-MEIRL. They describe the spatial extent of activities, the distribution of visited POIs, consistency in movement scale, and progress in route length. Table~\ref{tab:ablation} compares the complete model with the ablated model.

\begin{table*}[t]
\caption{Ablation results for route morphology features}
\label{tab:ablation}
\centering
\begin{threeparttable}
\renewcommand{\arraystretch}{1.12}
\begin{tabular*}{\textwidth}{@{\extracolsep{\fill}}lccccc@{}}
\toprule
Model & POI-F1 $\uparrow$ & Edit-Sim $\uparrow$ & Ang-Dev $\downarrow$ & Len-Dev $\downarrow$ & Time-Dev $\downarrow$ \\
\midrule
SA-MEIRL & \textbf{0.3169} & \textbf{0.1770} & \textbf{0.4396} & \textbf{0.6075} & \textbf{0.3720} \\
SA-MEIRL w/o Morph. & 0.3027 & 0.1558 & 0.4663 & 0.6370 & 0.4740 \\
\bottomrule
\end{tabular*}
\begin{tablenotes}[flushleft]
\item \textit{Note.} Both models use the same random seed (42) and identical training, validation, and test sets. The abbreviation w/o Morph. indicates the removal of route morphology features from the POI selection reward function.
\end{tablenotes}
\end{threeparttable}
\end{table*}

Removing route morphology features reduces model performance across all five metrics. POI-F1 decreases from 0.3169 to 0.3027, and Edit-Sim decreases from 0.1770 to 0.1558, representing declines of 4.5\% and 12.0\%, respectively. These results suggest that route morphology features also provide useful information about tourists' POI choices and visit order. As visited POIs form a spatial pattern, the suitability of a candidate POI depends partly on its location relative to the existing activity area. It also depends on how closely the next travel distance matches previous movement distances and how the additional visit changes the overall route configuration. Incorporating this information helps the model identify subsequent POIs that fit the existing visit sequence.

For spatial and temporal organization, removing route morphology features increases Ang-Dev and Len-Dev by 6.1\% and 4.9\%, respectively. Time-Dev increases from 0.3720 to 0.4740, a rise of 27.4\%. A further comparison of the generated routes shows that the average number of visits after the starting POI increases from 4.45 to 5.73. The number of daily routes reaching the maximum number of visits also increases from 4 to 44. Additional visits increase cumulative dwell time and contribute to a larger deviation in total travel time from the observed itineraries.

Overall, route morphology features help maintain spatial coherence across successive POI choices. They also help regulate the number of visits and the overall duration of daily itineraries. These findings highlight the close relationship between tourists' POI choices and the overall organization of their itineraries. They also provide a basis for examining the relative importance of POI preferences and route-organization preferences at different stages of an itinerary.

\subsection{Preference Interpretation}\label{subsec:preference-analysis}

To examine the trade-off between POI and route preferences, we focus on decisions where the two preferences favor different candidate POIs. For example, one candidate may better match tourists' POI preferences, while another may better maintain the spatial and temporal organization of the current itinerary. We classify observed choices into two categories based on the relative magnitude of the two preference contributions. A selected POI with a high POI-preference contribution and a low route-organization contribution represents a \textit{POI-oriented choice}. The opposite combination represents a \textit{route-oriented choice}.

Figure~\ref{fig:tradeoff-choice} shows the distribution of these two types of choices across route progress and elapsed time ratio. Panel A groups decisions by route progress within each daily itinerary. In the first 0--20\% of the route, POI-oriented choices account for 84.2\%, while route-oriented choices account for only 15.8\%. At this stage, tourists have visited relatively few POIs, and the spatial structure of the itinerary is still taking shape. This gives tourists greater flexibility in selecting subsequent POIs. In the 20--40\% segment, the two categories become more balanced, accounting for 54.2\% and 45.8\%, respectively. Route-oriented choices first become the majority in the 40--60\% segment, reaching 63.6\%. Their share increases further to 67.7\% in the 60--80\% segment and remains at 60.0\% in the final 80--100\% segment. Overall, POI preferences are more prominent in the early stages of an itinerary, while route-organization preferences become more prominent in the later stages.

\begin{figure*}[t]
  \centering
  \includegraphics[width=0.92\textwidth]{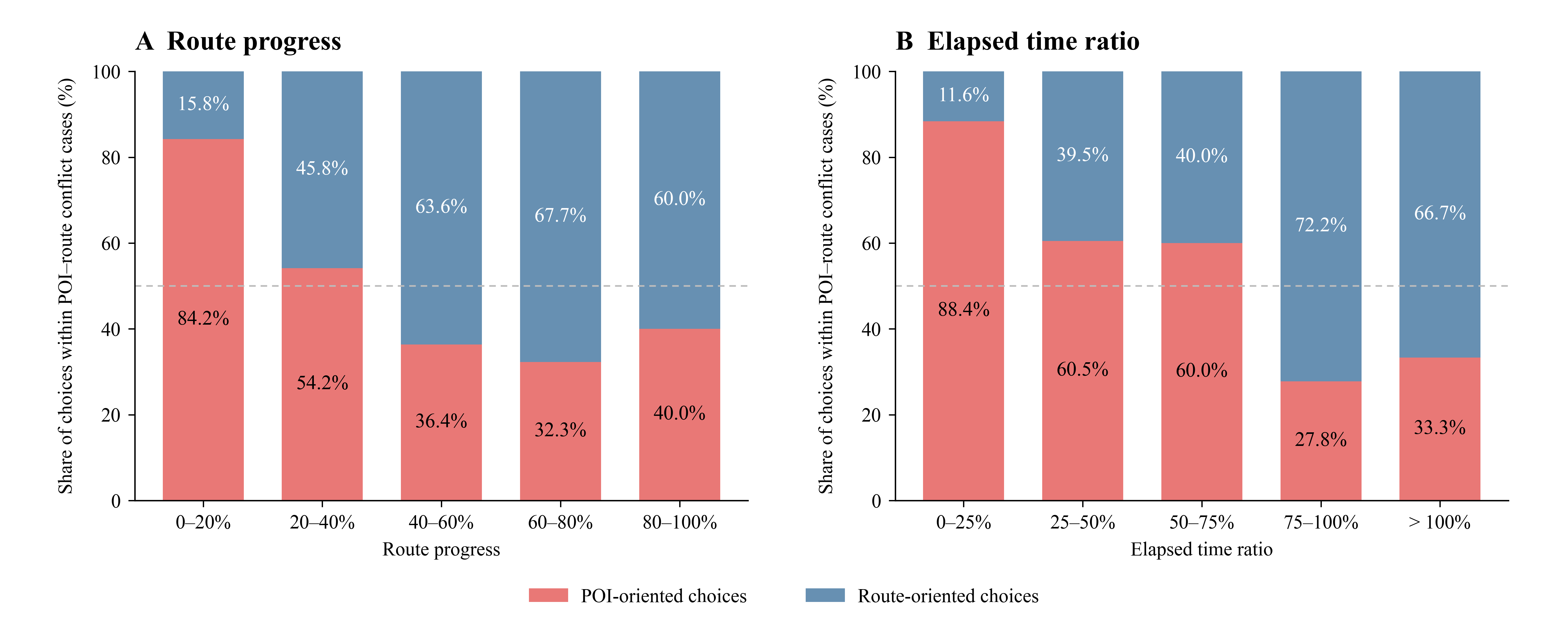}
  \caption{Distribution of POI-oriented and route-oriented choices across route progress and elapsed time. Panel A shows route progress, calculated as the number of completed transitions divided by the total number of transitions in the observed daily route. Panel B shows the elapsed time ratio, calculated as accumulated route time divided by the target daily travel time estimated from the training data. The y-axis shows the percentage of each choice type among POI--route conflict cases in each interval. Pink and blue represent POI-oriented and route-oriented choices. The dashed line marks the 50\% reference level.}
  \label{fig:tradeoff-choice}
\end{figure*}

Panel B shows how the distribution of the two choice types changes with elapsed time. During the first 0--25\% of the target daily travel time, POI-oriented choices account for 88.4\%. Their share decreases to 60.5\% and 60.0\% in the 25--50\% and 50--75\% intervals, respectively. When elapsed time reaches 75--100\% of the target daily travel time, the share of route-oriented choices rises to 72.2\%. It remains at 66.7\% after the target time is exceeded. These results suggest that POI preferences play a greater role when tourists have ample time available. As the remaining time decreases, travel time to the next POI, dwell time, and compatibility with the current route become increasingly important in subsequent choices.

\begin{table*}[t]
\caption{Continuous tests of the POI--route trade-off}
\label{tab:tradeoff-robustness}
\centering
\begin{threeparttable}
\renewcommand{\arraystretch}{1.12}
\begin{tabular*}{\textwidth}{@{\extracolsep{\fill}}llcccc@{}}
\toprule
Analysis & Context variable & Slope & 95\% CI & Cluster $p$ & Spearman $\rho$ \\
\midrule
Balance index & Route progress & $-0.829$ & $[-0.929, -0.725]$ & $<0.001$ & $-0.578$ ($<0.001$) \\
Balance index & Elapsed-time ratio & $-0.197$ & $[-0.299, -0.139]$ & $<0.001$ & $-0.575$ ($<0.001$) \\
Relative route advantage & Route progress & 2.322 & $[1.949, 2.696]$ & $<0.001$ & 0.414 ($<0.001$) \\
Relative route advantage & Elapsed-time ratio & 0.449 & $[0.305, 0.706]$ & $<0.001$ & 0.413 ($<0.001$) \\
\bottomrule
\end{tabular*}
\begin{tablenotes}[flushleft]
\item \textit{Note.} Slopes are estimated using 595 POI choices with trip-clustered standard errors. The 95\% confidence intervals are obtained from 10,000 trip-cluster bootstrap resamples. Spearman correlations provide a rank-based robustness check. Values in parentheses indicate the corresponding $p$-values.
\end{tablenotes}
\end{threeparttable}
\end{table*}

To examine whether these trends depend on the selected intervals, we further analyze the two continuous measures introduced above, namely the balance index and relative route advantage. As shown in Table~\ref{tab:tradeoff-robustness}, the balance index decreases significantly with route progress and elapsed time ratio, with slopes of $-0.829$ and $-0.197$, respectively (both $p<0.001$). Relative route advantage increases significantly along both dimensions, with slopes of 2.322 and 0.449, respectively (both $p<0.001$). The 95\% confidence intervals for all four slopes exclude zero. The Spearman correlations show consistent directions.

These results support the trends observed in Figure~\ref{fig:tradeoff-choice}. As the daily itinerary progresses, tourists' choices gradually shift from POI-oriented to route-oriented choices. Route-oriented choices first account for more than half of the observed conflict cases in the 40--60\% route-progress segment. For elapsed time, this occurs in the 75--100\% interval. This pattern suggests that the spatial distribution of previously visited POIs may influence subsequent choices even when tourists still have considerable time available.

We next examine how preferences vary with trip duration. We divide the itineraries into single-day and multi-day trips and compare two training strategies. Pooled training uses all itineraries to learn a shared preference model. Split training learns separate models for single-day and multi-day itineraries. Table~\ref{tab:training-strategy} compares the performance of these two strategies.

\begin{table*}[t]
\caption{Comparison of pooled and split training based on trip duration}
\label{tab:training-strategy}
\centering
\begin{threeparttable}
\renewcommand{\arraystretch}{1.12}
\begin{tabular*}{\textwidth}{@{\extracolsep{\fill}}llccc@{}}
\toprule
Trip type & Metric & Pooled & Split & Delta \\
\midrule
Single-day & POI-F1 $\uparrow$ & 0.3161 & \textbf{0.3328} & $-0.0167$ \\
Single-day & Edit-Sim $\uparrow$ & 0.1940 & \textbf{0.2110} & $-0.0170$ \\
Single-day & Ang-Dev $\downarrow$ & 0.4564 & \textbf{0.4385} & 0.0179 \\
Single-day & Len-Dev $\downarrow$ & \textbf{0.6102} & 0.6238 & $-0.0136$ \\
Single-day & Time-Dev $\downarrow$ & \textbf{0.3482} & 0.4427 & $-0.0945$ \\
\midrule
Multi-day & POI-F1 $\uparrow$ & \textbf{0.3176} & 0.2833 & 0.0343 \\
Multi-day & Edit-Sim $\uparrow$ & \textbf{0.1632} & 0.1218 & 0.0413 \\
Multi-day & Ang-Dev $\downarrow$ & \textbf{0.4260} & 0.4487 & $-0.0227$ \\
Multi-day & Len-Dev $\downarrow$ & \textbf{0.6053} & 0.6071 & $-0.0018$ \\
Multi-day & Time-Dev $\downarrow$ & 0.3914 & \textbf{0.3519} & 0.0394 \\
\bottomrule
\end{tabular*}
\begin{tablenotes}[flushleft]
\item \textit{Note.} All models use the same random seed (42). The test set contains 69 daily routes from single-day trips and 85 daily routes from multi-day trips. Delta is calculated as Pooled minus Split using unrounded values. Bold values indicate the better result for each metric within each trip type.
\end{tablenotes}
\end{threeparttable}
\end{table*}

For single-day itineraries, split training performs better in POI selection, visit order, and angular deviation. POI-F1 increases from 0.3161 to 0.3328, and Edit-Sim increases from 0.1940 to 0.2110. Ang-Dev decreases from 0.4564 to 0.4385. These itineraries may therefore share more consistent patterns of local movement and consecutive visits. Training a separate model helps capture the POI combinations and visit sequences specific to this group. Pooled training performs better in path length and time arrangement. Compared with split training, Len-Dev decreases from 0.6238 to 0.6102, and Time-Dev decreases from 0.4427 to 0.3482. These results suggest that split training better reproduces specific POI combinations and visit sequences, while pooled training better captures the overall travel distance and duration of single-day itineraries.

For multi-day itineraries, pooled training performs better on POI-F1, Edit-Sim, and Ang-Dev. Compared with split training, POI-F1 increases from 0.2833 to 0.3176, and Edit-Sim increases from 0.1218 to 0.1632. Ang-Dev decreases from 0.4487 to 0.4260. The two strategies achieve similar Len-Dev values, with a difference of only 0.0018. Multi-day itineraries vary in trip duration, activity areas, and the organization of visits across days. This variation gives rise to more diverse combinations of POIs. Pooled training draws on shared patterns of POI selection and movement across trip types, providing a broader basis for learning visit sequences. Split training performs better in time arrangement, reducing Time-Dev from 0.3914 to 0.3519. This suggests that a separate model can better capture the daily time allocation patterns of multi-day itineraries.

To further examine preference differences across trip durations, we compare representative feature weights learned by the Pooled, Single, and Multi models. Table~\ref{tab:feature-weights} reports the results.

\begin{table}[t]
\caption{Comparison of representative feature weights}
\label{tab:feature-weights}
\centering
\begin{threeparttable}
\renewcommand{\arraystretch}{1.12}
\begin{tabular*}{\columnwidth}{@{\extracolsep{\fill}}lrrr@{}}
\toprule
Feature & Pooled & Single & Multi \\
\midrule
Dist-Cost & $-3.6164$ & $-3.8219$ & $-3.7471$ \\
Step-Cons & 1.0955 & 1.5058 & 1.0193 \\
Sem-Cont & 0.9975 & 1.2566 & 0.9586 \\
Start-Disp & $-0.5043$ & $-0.8260$ & $-0.3355$ \\
Env-$\Delta$ & $-0.0405$ & 0.0173 & $-0.1072$ \\
Spread-$\Delta$ & $-0.0548$ & $-0.1142$ & $-0.2006$ \\
\bottomrule
\end{tabular*}
\begin{tablenotes}[flushleft]
\footnotesize
\item \textit{Note.} Dist-Cost denotes travel distance cost. Step-Cons denotes step-length consistency. Sem-Cont denotes semantic continuity between the current and candidate POIs. Start-Disp denotes displacement from the trip origin. Env-$\Delta$ and Spread-$\Delta$ denote increases in the bounding-box area and radius of gyration of the entire trip after adding a candidate POI, respectively. Positive weights increase the candidate POI score, while negative weights indicate a penalizing effect.
\end{tablenotes}
\end{threeparttable}
\end{table}

All three models favor shorter travel distances, more consistent step lengths, and greater semantic continuity, as indicated by the negative weight on Dist-Cost and positive weights on Step-Cons and Sem-Cont. The Single model places greater emphasis on consistency in movement scale and continuity in visit themes. Its weights for Step-Cons and Sem-Cont are 1.5058 and 1.2566, respectively, compared with 1.0193 and 0.9586 in the Multi model. The Single model also assigns a stronger negative weight to Start-Disp ($-0.8260$) than the Multi model ($-0.3355$). This indicates that the distance between a candidate POI and the trip origin has a stronger influence on POI scores in single-day itineraries. Tourists tend to organize visits within a relatively concentrated area and maintain similar travel distances and visit themes across consecutive stops. These patterns may also explain the advantage of split training in POI selection and visit order for single-day itineraries.

Among the six representative features, Env-$\Delta$ is the only one that changes sign between the Single and Multi models. The Single model assigns it a small positive weight of 0.0173, while the Multi model assigns it a negative weight of $-0.1072$. This difference may reflect how tourists organize their activities across space. Single-day itineraries often cover a relatively concentrated area. Tourists can visit POIs in different directions around the trip origin and extend their activity area while remaining close to the starting point. Multi-day itineraries often involve shifts between activity areas across days. As tourists visit more areas, further expansion of the overall activity space may increase travel costs between areas. The Multi model therefore places a stronger penalty on POIs that further expand the spatial extent of the trip.

Both the Single and Multi models assign negative weights to Spread-$\Delta$, at $-0.1142$ and $-0.2006$, respectively. Both models penalize increases in the spatial dispersion of visited POIs, with a stronger penalty in the Multi model. Spatial extent and spatial dispersion describe different aspects of itinerary organization. The former captures changes in the boundary of the activity area, while the latter measures how widely visited POIs are distributed around their spatial center. In the Single model, the weight of Env-$\Delta$ is close to zero, while that of Spread-$\Delta$ is negative. This suggests that single-day itineraries allow some expansion of the activity area while maintaining a relatively concentrated distribution of visits.

Taken together, the weights of Start-Disp, Env-$\Delta$, and Spread-$\Delta$ reveal different spatial constraints across trip durations. Single-day itineraries place greater emphasis on proximity to the trip origin. Multi-day itineraries allow greater movement away from the origin but impose stronger penalties on further expansion and dispersion of the overall activity space. This pattern allows tourists to move between activity areas across days while maintaining spatial coherence throughout the trip.

\subsection{Illustrative Case Study}\label{subsec:case-study}

To illustrate the differences observed in the aggregate evaluation, we examine a two-day itinerary generated by SA-MEIRL and Markov-1. Markov-1 is used as the main comparison because its overall performance is closest to SA-MEIRL and it achieves a slightly higher Edit-Sim. The case study compares the number of generated POIs, average turning angle, total activity time, and the first-and-second-half time ratio. A ratio closer to 1 indicates a more even distribution of activity time between the first and second halves of the day.

\begin{table*}[t]
\caption{Comparison of route organization metrics in the case study}
\label{tab:case-study}
\centering
\begin{threeparttable}
\renewcommand{\arraystretch}{1.12}
\begin{tabular*}{\textwidth}{@{\extracolsep{\fill}}llcccc@{}}
\toprule
Day & Model & No. of POIs & Avg. turning angle & First/second-half time ratio & Total time \\
\midrule
Day 1 & SA-MEIRL & 5 & 79.2$^\circ$ & 0.92 & 706.5 min \\
Day 1 & Markov-1 & 3 & 117.8$^\circ$ & 0.50 & 366.0 min \\
Day 2 & SA-MEIRL & 5 & 56.3$^\circ$ & 0.76 & 645.9 min \\
Day 2 & Markov-1 & 3 & 117.4$^\circ$ & 1.99 & 366.0 min \\
\bottomrule
\end{tabular*}
\begin{tablenotes}[flushleft]
\item \textit{Note.} No. of POIs denotes the generated route length. A smaller average turning angle indicates smoother spatial progression. Total time is reported in minutes.
\end{tablenotes}
\end{threeparttable}
\end{table*}

The results show that SA-MEIRL generates five POIs on both days, while Markov-1 generates three. The total activity times of SA-MEIRL are 706.5 and 645.9 minutes, compared with 366.0 minutes for Markov-1 on both days. SA-MEIRL therefore forms longer day-level visit sequences and covers more of the available daily time.
The two models also differ clearly in spatial organization. SA-MEIRL has average turning angles of 79.2$^\circ$ and 56.3$^\circ$ on Days 1 and 2, compared to 117.8$^\circ$ and 117.4$^\circ$ for Markov-1. Figure~\ref{fig:case-study} further shows that SA-MEIRL produces smoother directional changes and more continuous spatial progression between visited locations. Markov-1 relies more strongly on local transitions between adjacent POIs, leading to larger directional changes over the complete route.

\begin{figure*}[t]
  \centering
  \includegraphics[width=0.92\textwidth]{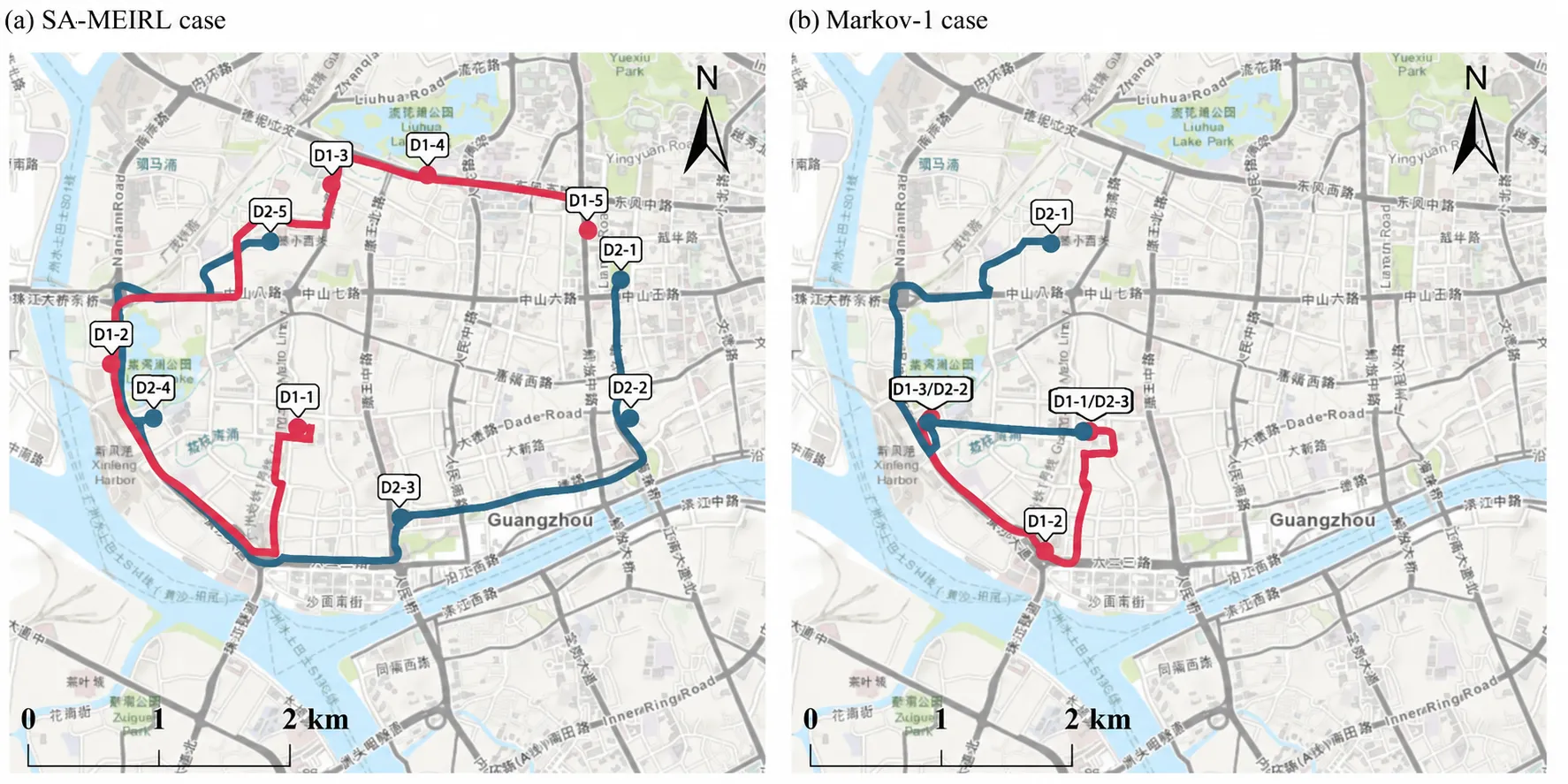}
  \caption{Comparison of generated routes in the illustrative case study: (a) SA-MEIRL; (b) Markov-1.}
  \label{fig:case-study}
\end{figure*}

The intra-day time arrangements also differ. The first-and-second-half time ratios for SA-MEIRL are 0.92 and 0.76, both relatively close to 1. The corresponding values for Markov-1 are 0.50 and 1.99, indicating a less even distribution of time between the two halves of the day. Considering route length, directional change and time arrangement together, the case study is consistent with the aggregate results: SA-MEIRL produces a more complete daily visit sequence, smoother spatial progression, and a more balanced intra-day schedule.

\section{Discussion}\label{sec:discussion}
\subsection{Formation of Travel Preferences}\label{subsec:planning-preferences}

This study shows that the relative importance of POI preferences and route preferences changes as the itinerary progresses. At the beginning of a trip, the value of visiting a POI has a stronger influence on the POI choice. As the route develops and more time is consumed, factors related to spatiotemporal organization at the route level become increasingly important. One possible explanation is that tourists have different levels of \textit{choice flexibility} at different stages of the day. Early in the itinerary, substantial time remains and only a short route has been formed. Even if a high-value POI is relatively far away or requires a change in movement direction, there is still considerable room to adjust the later part of the itinerary. Tourists can therefore place greater emphasis on whether a destination is worth visiting.

As the itinerary progresses, earlier visit decisions gradually change the conditions under which later choices are made. The tourist's current location, previously visited places, the spatial extent already covered, and the remaining time all affect whether a candidate POI still fits the route. A highly attractive POI may become less suitable later in the day if reaching it requires substantial backtracking or consumes too much of the remaining time. This creates a form of \textit{path dependence}: earlier choices do not simply form the completed part of the route, but also continuously redefine which later destinations remain feasible.

These constraints become stronger toward the end of the day. As the remaining time decreases, both the number of possible visits and the spatial range that can still be covered become more limited. The route therefore gradually shifts from expansion toward completion. Tourists must pay greater attention to how the remaining activities can be completed from the current location within the available time, making route continuity, spatial compactness, and temporal feasibility increasingly important. This helps explain why the relative contribution of route preferences increases with route progress and elapsed time. Rather than treating POI attractiveness, distance cost, or travel time as fixed weights, our results support a view of planning preference as \textit{state dependent}: the relative suitability of the same candidate POI may change across different stages of the route.

This interpretation also suggests that the spatial organization of a tourist itinerary is not determined only once. A route is formed gradually through a sequence of decisions, and each new visit changes the spatial and temporal conditions of the next decision. Travel preferences are therefore better understood as a continuously updated process than as a fixed set of objectives determined before departure. Differences in spatial features over trip duration provide additional evidence of this contextual dependence. Single-day and multi-day trips do not impose exactly the same constraints on activity range, although movement cost, step consistency, and semantic continuity show relatively stable directions across both settings. This suggests that preferences related to movement cost, step consistency, and semantic continuity remain relatively stable, whereas preferences for activity range and spatial expansion vary with trip duration.

\subsection{Practical Implications}\label{subsec:tourism-practice}

The study results have direct implications for tourist itinerary recommendation systems. Existing systems often rank candidate POIs according to user interests, POI popularity, distance, or expected travel time, while applying relatively stable scoring rules throughout the planning process. Our results suggest that the suitability of a candidate POI also depends on when it is considered. Early in the itinerary, the system can allow a wider spatial range and greater travel tolerance for high-value POIs, giving tourists more opportunities to complete important visits. As the day progresses, greater weight can gradually be placed on remaining time, route continuity, and spatial compactness. Recommendation strategies can therefore move from fixed ranking toward dynamic adjustment according to the current route stage.

This idea is particularly relevant to multi-day itinerary planning. Multi-day trips often expand across different areas over time, so keeping each day within a very small activity range may be unnecessarily restrictive. At the same time, if the daily routes are poorly connected, the complete trip may become overly dispersed. A planning system can use the areas already covered on previous days together with the current trip progress to determine when it is appropriate to enter a new activity area and when further spatial expansion should be limited. This can provide a better balance between cross-day exploration and overall spatial coordination than simply combining several independently generated day trips.

The findings can also inform destination management. The role of a POI cannot be judged only by its popularity or intrinsic attractiveness. Some locations may not be primary attractions, yet they can play an important role in connecting different activity areas, reducing backtracking, or fitting into the limited time remaining later in the day. Such places may therefore have substantial value for route organization. When recommending itineraries, combining attractions or managing visitor flows, destination managers can consider both the attractiveness of individual POIs and their positions within broader tourist routes. For example, secondary POIs located along common movement directions near major attractions may provide natural follow-up choices and help distribute visitors across a wider set of areas.

Dynamic planning can also support itinerary adjustment when unexpected conditions disrupt an original plan. If congestion, weather, temporary closure, or travel delay changes the feasible route, alternative recommendations do not need to be based only on POI similarity or rating. They can also account for the route already completed, the tourist's current location, and the remaining time. More exploration can be allowed earlier in the itinerary, while later recommendations can prioritize destinations that follow naturally from the current location and require limited additional travel. In this way, tourist itinerary planning can move from one-time route generation toward dynamic decision support that continues to update throughout the actual travel process.

\section{Conclusion}\label{sec:conclusion}

To support itinerary planning for tourists, this study develops an integrated analytical framework that first extracts real-world multi-day travel itineraries from increasingly prevalent travelogue data on social media platforms, before enriching them with spatial, temporal and semantic information from a local POI database. Based on the enriched itinerary data, we then propose a SA-MEIRL model to learn implicit preferences from observed tourist travel behavior, including both preferences for individual POIs and those for the structural coherence of routes. Specifically, the model uses an IRL approach to capture the joint effects of POI preferences and route preferences on the choice of the next POI, which can then be used to generate realistic tourist itineraries for planning and recommendation. In this way, the study considers both the POIs tourists choose to visit and how they are organized during the travel process.

SA-MEIRL achieves a POI-F1 score comparable to that of the best-performing baseline and the lowest deviations in turning angle, path length, and total travel time. Removing route morphology features reduces both POI-F1 and sequence edit similarity and increases all three deviations. These findings suggest that the spatial structure of an emerging route provides useful information about which POIs tourists are likely to visit next and how these visits are organized over time. More importantly, the relative roles of POI preferences and route preferences change as the itinerary progresses. Early in the itinerary, observed choices are more strongly associated with POI preferences. As the route progresses and elapsed time increases, route preferences become more important. There also exists variation based on the trip duration. Single-day itineraries tend to remain more concentrated around the starting area, whereas multi-day trips allow daily activities to extend farther while placing stronger constraints on excessive spatial dispersion across the whole trip.

Overall, these findings suggest that itinerary planning is not a one-time ranking of candidate POIs. Instead, it is a sequential decision process that changes with the route already completed and the time remaining. The same POI may therefore be more or less suitable at different stages of an itinerary. Learning such state-dependent planning preferences from observed travel behavior can help generate itineraries that better reflect how tourists actually organize their trips.

Despite these contributions, several limitations remain. First, the data come from a single social media platform. The content may be influenced by platform recommendations and commercial promotion, which can cause highly exposed POIs to appear more frequently in the dataset. Future studies could combine data from multiple tourism and social media platforms to further validate the uncovered preferences. Second, the current travel times estimated are mainly based on travel time by car. In practice, tourists may also travel by public transport, walking, or other modes, and thus estimated travel times may differ from car-based travel times. Future work could incorporate travel times for multiple transport modes and use them to represent movement costs more accurately. Finally, the current model mainly learns shared preferences at the group level and captures individual differences only to a limited extent. Future research could introduce richer tourist information and further develop personalized preference learning and dynamic itinerary planning to better support different travel needs.

\printcredits

\bibliographystyle{cas-model2-names}
\bibliography{cas-refs}

@article{xiang2010role,
  author = {Xiang, Zheng and Gretzel, Ulrike},
  title = {Role of social media in online travel information search},
  journal = {Tourism Management},
  volume = {31},
  number = {2},
  pages = {179--188},
  year = {2010},
  doi = {10.1016/j.tourman.2009.02.016}
}

@inproceedings{basuroy2011interactive,
  author = {Basu Roy, Senjuti and Das, Gautam and Amer-Yahia, Sihem and Yu, Cong},
  title = {Interactive itinerary planning},
  booktitle = {2011 IEEE 27th International Conference on Data Engineering},
  pages = {15--26},
  year = {2011},
  publisher = {IEEE},
  doi = {10.1109/ICDE.2011.5767920}
}

@article{ruizmeza2022systematic,
  author = {Ruiz-Meza, J. and Montoya-Torres, J. R.},
  title = {A systematic literature review for the tourist trip design problem: Extensions, solution techniques and future research lines},
  journal = {Operations Research Perspectives},
  volume = {9},
  pages = {100228},
  year = {2022},
  doi = {10.1016/j.orp.2022.100228}
}

@article{zheng2020navigating,
  author = {Zheng, W. and Liao, Z. and Lin, Z.},
  title = {Navigating through the complex transport system: A heuristic approach for city tourism recommendation},
  journal = {Tourism Management},
  volume = {81},
  pages = {104162},
  year = {2020},
  doi = {10.1016/j.tourman.2020.104162}
}

@article{cai2018itinerary,
  author = {Cai, G. and Lee, K. and Lee, I.},
  title = {Itinerary recommender system with semantic trajectory pattern mining from geo-tagged photos},
  journal = {Expert Systems with Applications},
  volume = {94},
  pages = {32--40},
  year = {2018},
  doi = {10.1016/j.eswa.2017.10.049}
}

@article{chen2020personalized,
  author = {Chen, L. and Zhang, L. and Cao, S. and Wu, Z. and Cao, J.},
  title = {Personalized itinerary recommendation: Deep and collaborative learning with textual information},
  journal = {Expert Systems with Applications},
  volume = {144},
  pages = {113070},
  year = {2020},
  doi = {10.1016/j.eswa.2019.113070}
}

@article{chen2023multiobjective,
  author = {Chen, Lei and Zhu, Guixiang and Liang, Weichao and Wang, Youquan},
  title = {Multi-objective reinforcement learning approach for trip recommendation},
  journal = {Expert Systems with Applications},
  volume = {226},
  pages = {120145},
  year = {2023},
  doi = {10.1016/j.eswa.2023.120145}
}

@article{xu2024selection,
  author = {Xu, Bo and Li, Xiangqian and Fan, Zhi-Ping},
  title = {Selection and visiting sequence of daily attractions: Multi-day travel itinerary recommendation based on multi-source online data},
  journal = {Expert Systems with Applications},
  volume = {246},
  pages = {123895},
  year = {2024},
  doi = {10.1016/j.eswa.2024.123895}
}

@article{halder2024survey,
  author = {Halder, S. and Lim, K. H. and Chan, J. and Zhang, X.},
  title = {A survey on personalized itinerary recommendation: From optimisation to deep learning},
  journal = {Applied Soft Computing},
  volume = {152},
  pages = {111200},
  year = {2024},
  doi = {10.1016/j.asoc.2023.111200}
}

@article{mckercher2008movement,
  author = {McKercher, B. and Lau, G.},
  title = {Movement patterns of tourists within a destination},
  journal = {Tourism Geographies},
  volume = {10},
  number = {3},
  pages = {355--374},
  year = {2008},
  doi = {10.1080/14616680802236352}
}

@article{caldeira2020spatiotemporal,
  author = {Caldeira, A. M. and Kastenholz, E.},
  title = {Spatiotemporal tourist behaviour in urban destinations: A framework of analysis},
  journal = {Tourism Geographies},
  volume = {22},
  number = {1},
  pages = {22--50},
  year = {2020},
  doi = {10.1080/14616688.2019.1611909}
}

@article{golden1987orienteering,
  author = {Golden, B. L. and Levy, L. and Vohra, R.},
  title = {The orienteering problem},
  journal = {Naval Research Logistics},
  volume = {34},
  number = {3},
  pages = {307--318},
  year = {1987},
  doi = {10.1002/1520-6750(198706)34:3<307::AID-NAV3220340302>3.0.CO;2-D}
}

@article{vansteenwegen2007mobile,
  author = {Vansteenwegen, P. and Van Oudheusden, D.},
  title = {The Mobile Tourist Guide: An OR opportunity},
  journal = {OR Insight},
  volume = {20},
  number = {3},
  pages = {21--27},
  year = {2007},
  doi = {10.1057/ori.2007.17}
}

@article{lim2019tour,
  author = {Lim, K. H. and Chan, J. and Karunasekera, S. and Leckie, C.},
  title = {Tour recommendation and trip planning using location-based social media: A survey},
  journal = {Knowledge and Information Systems},
  volume = {60},
  number = {3},
  pages = {1247--1275},
  year = {2019},
  doi = {10.1007/s10115-018-1297-4}
}

@article{gavalas2014mobile,
  author = {Gavalas, D. and Konstantopoulos, C. and Mastakas, K. and Pantziou, G.},
  title = {Mobile recommender systems in tourism},
  journal = {Journal of Network and Computer Applications},
  volume = {39},
  pages = {319--333},
  year = {2014},
  doi = {10.1016/j.jnca.2013.04.006}
}

@incollection{souffriau2010tourist,
  author = {Souffriau, W. and Vansteenwegen, P.},
  title = {Tourist trip planning functionalities: State-of-the-art and future},
  booktitle = {Current Trends in Web Engineering},
  editor = {Daniel, F. and Facca, F. M.},
  series = {Lecture Notes in Computer Science},
  volume = {6385},
  pages = {474--485},
  publisher = {Springer},
  address = {Berlin, Heidelberg},
  year = {2010},
  doi = {10.1007/978-3-642-16985-4_46}
}

@inproceedings{taylor2018travel,
  author = {Taylor, K. and Lim, K. H. and Chan, J.},
  title = {Travel itinerary recommendations with must-see points-of-interest},
  booktitle = {Companion Proceedings of The Web Conference 2018},
  pages = {1198--1205},
  year = {2018},
  doi = {10.1145/3184558.3191558}
}

@article{vansteenwegen2011city,
  author = {Vansteenwegen, P. and Souffriau, W. and Vanden Berghe, G. and Van Oudheusden, D.},
  title = {The city trip planner: An expert system for tourists},
  journal = {Expert Systems with Applications},
  volume = {38},
  number = {6},
  pages = {6540--6546},
  year = {2011},
  doi = {10.1016/j.eswa.2010.11.085}
}

@article{halder2022efficient,
  author = {Halder, S. and Lim, K. H. and Chan, J. and Zhang, X.},
  title = {Efficient itinerary recommendation via personalized POI selection and pruning},
  journal = {Knowledge and Information Systems},
  volume = {64},
  number = {4},
  pages = {963--993},
  year = {2022},
  doi = {10.1007/s10115-021-01648-3}
}

@incollection{brilhante2014tripbuilder,
  author = {Brilhante, I. and Macedo, J. A. and Nardini, F. M. and Perego, R. and Renso, C.},
  title = {TripBuilder: A tool for recommending sightseeing tours},
  booktitle = {Advances in Information Retrieval},
  editor = {de Rijke, M. and Kenter, T. and de Vries, A. P. and Zhai, C. and de Jong, F. and Radinsky, K. and Hofmann, K.},
  series = {Lecture Notes in Computer Science},
  volume = {8416},
  pages = {771--774},
  publisher = {Springer},
  address = {Cham},
  year = {2014},
  doi = {10.1007/978-3-319-06028-6_93}
}

@article{lew2006modeling,
  author = {Lew, A. and McKercher, B.},
  title = {Modeling tourist movements: A local destination analysis},
  journal = {Annals of Tourism Research},
  volume = {33},
  number = {2},
  pages = {403--423},
  year = {2006},
  doi = {10.1016/j.annals.2005.12.002}
}

@inproceedings{gambs2012next,
  author = {Gambs, S. and Killijian, M.-O. and Nunez del Prado Cortez, M.},
  title = {Next place prediction using mobility Markov chains},
  booktitle = {Proceedings of the First Workshop on Measurement, Privacy, and Mobility},
  pages = {1--6},
  year = {2012},
  doi = {10.1145/2181196.2181199}
}

@article{liu2016predicting,
  author = {Liu, Q. and Wu, S. and Wang, L. and Tan, T.},
  title = {Predicting the next location: A recurrent model with spatial and temporal contexts},
  journal = {Proceedings of the AAAI Conference on Artificial Intelligence},
  volume = {30},
  number = {1},
  pages = {194--200},
  year = {2016},
  doi = {10.1609/aaai.v30i1.9971}
}

@inproceedings{ng2000algorithms,
  author = {Ng, A. Y. and Russell, S. J.},
  title = {Algorithms for inverse reinforcement learning},
  booktitle = {Proceedings of the Seventeenth International Conference on Machine Learning},
  pages = {663--670},
  publisher = {Morgan Kaufmann},
  year = {2000}
}

@inproceedings{abbeel2004apprenticeship,
  author = {Abbeel, P. and Ng, A. Y.},
  title = {Apprenticeship learning via inverse reinforcement learning},
  booktitle = {Proceedings of the Twenty-First International Conference on Machine Learning},
  pages = {1},
  year = {2004},
  doi = {10.1145/1015330.1015430}
}

@inproceedings{ziebart2008maximum,
  author = {Ziebart, B. D. and Maas, A. L. and Bagnell, J. A. and Dey, A. K.},
  title = {Maximum entropy inverse reinforcement learning},
  booktitle = {Proceedings of the Twenty-Third AAAI Conference on Artificial Intelligence},
  pages = {1433--1438},
  publisher = {AAAI Press},
  year = {2008}
}

@inproceedings{chen2016xgboost,
  author = {Chen, T. and Guestrin, C.},
  title = {XGBoost: A scalable tree boosting system},
  booktitle = {Proceedings of the 22nd ACM SIGKDD International Conference on Knowledge Discovery and Data Mining},
  pages = {785--794},
  year = {2016},
  doi = {10.1145/2939672.2939785}
}

@inproceedings{chen2016learning,
  author    = {Chen, Dawei and Ong, Cheng Soon and Xie, Lexing},
  title     = {Learning Points and Routes to Recommend Trajectories},
  booktitle = {Proceedings of the 25th ACM International Conference on Information and Knowledge Management},
  pages     = {2227--2232},
  year      = {2016},
  publisher = {Association for Computing Machinery},
  doi       = {10.1145/2983323.2983672}
}

@article{chen2023dynamicpoi,
  author  = {Chen, Jing and Jiang, Wenjun and Wu, Jie and Li, Kenli and Li, Keqin},
  title   = {Dynamic Personalized POI Sequence Recommendation with Fine-Grained Contexts},
  journal = {ACM Transactions on Internet Technology},
  volume  = {23},
  number  = {2},
  articleno = {32},
  pages   = {1--28},
  year    = {2023},
  doi     = {10.1145/3583687}
}

@article{zhao2023deep,
  title={A deep inverse reinforcement learning approach to route choice modeling with context-dependent rewards},
  author={Zhao, Zhan and Liang, Yuebing},
  journal={Transportation Research Part C: Emerging Technologies},
  volume={149},
  pages={104079},
  year={2023},
  publisher={Elsevier}
}

@article{liang2026analyzing,
  title={Analyzing sequential activity and travel decisions with interpretable deep inverse reinforcement learning},
  author={Liang, Yuebing and Wang, Shenhao and Yu, Jiangbo and Zhao, Zhan and Zhao, Jinhua and Pentland, Sandy},
  journal={Travel Behaviour and Society},
  volume={43},
  pages={101171},
  year={2026},
  publisher={Elsevier}
}

@article{tang2025routekg,
  title={Routekg: A knowledge graph-based framework for route prediction on road networks},
  author={Tang, Yihong and Zhao, Zhan and Deng, Weipeng and Lei, Shuyu and Liang, Yuebing and Ma, Zhenliang},
  journal={IEEE Transactions on Intelligent Transportation Systems},
  year={2025},
  publisher={IEEE}
}

@article{wang2026event,
  title={Event-aware analysis of cross-city visitor flows using large language models and social media data},
  author={Wang, Xiaohan and Zhao, Zhan and Wang, Ruiyu and Xu, Yang},
  journal={Transportation Research Part A: Policy and Practice},
  volume={209},
  pages={105023},
  year={2026},
  publisher={Elsevier}
}

@article{zhao2018individual,
  title={Individual mobility prediction using transit smart card data},
  author={Zhao, Zhan and Koutsopoulos, Haris N and Zhao, Jinhua},
  journal={Transportation research part C: emerging technologies},
  volume={89},
  pages={19--34},
  year={2018},
  publisher={Elsevier}
}

@article{zheng2026dataset,
  title={A dataset of tourist mobility networks across China derived from online travel blogs},
  author={Zheng, Yunhao and Wang, Jinhua and Zhang, Yi and Mou, Naixia and Liu, Yu},
  journal={Scientific Data},
  volume={13},
  number={1},
  pages={443},
  year={2026},
  publisher={Nature Publishing Group UK, London}
}

@article{krejcie1970determining,
  author = {Krejcie, Robert V. and Morgan, Daryle W.},
  title = {Determining Sample Size for Research Activities},
  journal = {Educational and Psychological Measurement},
  volume = {30},
  number = {3},
  pages = {607--610},
  year = 1970,
  issn = {0013-1644},
  urldate = {2026-12-14},
  month = sep,
  publisher = {SAGE Publications Inc},
  doi = {10.1177/001316447003000308},
  langid = {english},
  lccn = {3}
}

@article{breiman2001random,
  author = {Breiman, Leo},
  title = {Random Forests},
  journal = {Machine Learning},
  volume = {45},
  number = {1},
  pages = {5--32},
  year = 2001,
  issn = {1573-0565},
  urldate = {2026-12-14},
  month = oct,
  doi = {10.1023/A:1010933404324},
  langid = {english},
  lccn = {3}
}

@article{friedman2001greedy,
  author = {Friedman, Jerome H.},
  title = {Greedy Function Approximation: A Gradient Boosting Machine.},
  journal = {The Annals of Statistics},
  volume = {29},
  number = {5},
  pages = {1189--1232},
  year = 2001,
  issn = {0090-5364, 2168-8966},
  urldate = {2026-12-14},
  shorttitle = {Greedy Function Approximation},
  month = oct,
  publisher = {Institute of Mathematical Statistics},
  doi = {10.1214/aos/1013203451},
  langid = {english}
}

@article{geurts2006extremely,
  author = {Geurts, Pierre and Ernst, Damien and Wehenkel, Louis},
  title = {Extremely Randomized Trees},
  journal = {Machine Learning},
  volume = {63},
  number = {1},
  pages = {3--42},
  year = 2006,
  issn = {1573-0565},
  urldate = {2026-12-14},
  month = apr,
  doi = {10.1007/s10994-006-6226-1},
  langid = {english},
  lccn = {3}
}

@inproceedings{ke2017lightgbm,
  author = {Ke, Guolin and Meng, Qi and Finley, Thomas and Wang, Taifeng and Chen, Wei},
  title = {LightGBM: A Highly Efficient Gradient Boosting Decision Tree},
  volume = {30},
  year = 2017,
  url = {https://proceedings.nips.cc/paper/2017/hash/6449f44a102fde848669bdd9eb6b76fa-Abstract.html},
  urldate = {2026-12-14},
  shorttitle = {LightGBM},
  booktitle = {Advances in Neural Information Processing Systems},
  publisher = {Curran Associates, Inc.}
}

@article{ji2023survey,
  author = {Ji, Ziwei and Lee, Nayeon and Frieske, Rita and Yu, Tiezheng and Su, Dan},
  title = {Survey of Hallucination in Natural Language Generation},
  journal = {ACM Computing Surveys},
  volume = {55},
  number = {12},
  pages = {248:1--248:38},
  year = 2023,
  issn = {0360-0300},
  urldate = {2026-12-15},
  month = mar,
  doi = {10.1145/3571730},
  lccn = {1}
}

\appendix
\section{Travel Time Estimation}
\label{app:xgboost}

Querying an online routing service for every candidate POI pair incurs considerable overhead when the POI set is large. We therefore use supervised regression to estimate inter-POI driving times without making a separate API request for each pair during itinerary construction and generation. Without loss of generality, we focus on car travel time in this study, and reference travel time labels are thus obtained from the Amap driving-route API, with returned durations converted from seconds to minutes. The experiment compares regression models that approximate these reference times using POI attributes and spatial distance.

For an ordered pair of POIs $(u,v)$, the input vector is
\begin{equation}
\mathbf{x}_{uv}^{\mathrm{OD}}=
\left[d_{uv}^{\mathrm{hav}},c_u,c_v,z_u,z_v,
\lambda_u,\lambda_v,\phi_u,\phi_v\right],
\end{equation}
where $d_{uv}^{\mathrm{hav}}$ is the haversine distance in kilometers, $c_u$ and $c_v$ are the origin and destination cities, $z_u$ and $z_v$ are their districts, and $\lambda$ and $\phi$ denote WGS84 longitude and latitude in degrees. The city and district fields are one-hot encoded, while the distance and four coordinate fields are passed through as numerical inputs without scaling.

We compare seven regression models: linear regression, ridge regression, random forest \citep{breiman2001random}, extremely randomized trees \citep{geurts2006extremely}, gradient-boosted decision trees (GBDT) \citep{friedman2001greedy}, histogram-based gradient boosting (HistGB) \citep{ke2017lightgbm}, and XGBoost \citep{chen2016xgboost}. A constant predictor returning the training-target mean is included as a reference baseline. All estimators in the comparison use the same training and test inputs and the same feature definitions and categorical encoding. Sparse or dense encoder output is used according to the estimator's input requirements.

The random forest uses 300 trees, Extra Trees uses 500 trees, and ridge regression uses a regularization parameter of 1.0. XGBoost uses 500 boosting rounds, a maximum tree depth of 6, a learning rate of 0.05, and row and per-tree column subsampling ratios of 0.8. Its objective is squared-error regression. Random seed 42 is used for ridge regression and stochastic tree-based estimators; other settings are left at the estimator defaults unless specified. Performance is measured by mean absolute error (MAE), root mean squared error (RMSE), and the coefficient of determination ($R^2$).

\begin{table}[!htbp]
\centering
\caption{Comparison of regression models for estimating Amap reference driving times. The best value in each column is shown in bold.}
\label{tab:drive-time-model-comparison}
\footnotesize
\begin{tabular}{@{}lrrr@{}}
\hline
Model & MAE (min) & RMSE (min) & $R^2$\\
\hline
\textbf{XGBoost}
& \textbf{6.249}
& \textbf{8.104}
& \textbf{0.993}\\
Random forest
& 6.702 & 9.144 & 0.991\\
Extra Trees
& 6.795 & 9.488 & 0.990\\
HistGB
& 7.415 & 9.476 & 0.991\\
GBDT
& 11.007 & 13.760 & 0.980\\
Linear regression
& 11.645 & 15.303 & 0.975\\
Ridge regression
& 12.553 & 16.223 & 0.972\\
Training-mean baseline
& 79.333 & 97.456 & $-0.003$\\
\hline
\end{tabular}
\end{table}

As shown in Table~\ref{tab:drive-time-model-comparison}, XGBoost achieves the lowest MAE and RMSE and the highest $R^2$ among the compared models. Relative to random forest, its MAE and RMSE are lower by approximately 6.76\% and 11.37\%, respectively. Based on the comparative results, we select XGBoost as the inter-POI driving-time estimator for dataset construction and subsequent itinerary planning.

\section{Consistency Audit of LLM-based Itinerary Extraction}
\label{app:extraction-audit}

A total of 1,794 travelogues were successfully processed through LLM-based itinerary extraction. To evaluate the consistency of the extracted itineraries with their original travelogues, we conducted a manual audit before POI database matching. The audit unit was an individual travelogue, together with all daily routes extracted from it.

Following finite-population proportion estimation \citep{krejcie1970determining}, the required sample size was calculated as

\begin{equation}
n = \left\lceil
\frac{N z^{2} p(1-p)}{(N-1)e^{2}+z^{2}p(1-p)}
\right\rceil,
\label{eq:extraction-audit-sample-size}
\end{equation}
where $N=1{,}794$ is the population size, $z=1.96$ corresponds to a 95\% confidence level, $e=0.05$ is the margin of error, and $p=0.5$ is the conservative population proportion used for sample-size estimation. Based on these parameters, 317 travelogues were randomly sampled without replacement from the 1,794 successfully extracted records, comprising 612 daily routes and 2,764 visit records.

We manually compared the extracted itineraries with the titles and full texts of their corresponding travelogues using four error criteria: (1) \textit{unsupported POI addition}, where an extracted POI has no supporting evidence in the source text; (2) \textit{day-assignment error}, where a POI is assigned to a day that contradicts the explicit daily schedule; (3) \textit{visit-order error}, where the relative order of extracted POIs contradicts an explicitly described visiting sequence; and (4) \textit{itinerary-day-count error}, where the number of extracted itinerary days contradicts a complete daily schedule provided in the source text.

Each sampled travelogue was classified as either pass or fail. A travelogue was considered to have failed if at least one of the four errors was identified in any of its extracted daily routes. Of the 317 examined travelogues, 316 passed the evaluation, while one contained a day-assignment error. The overall travelogue-level pass proportion was calculated as

\begin{equation}
\widehat{P}_{\mathrm{pass}}
=\frac{N_{\mathrm{pass}}}{n}
=\frac{316}{317}
\approx 99.68\%,
\label{eq:extraction-audit-pass-rate}
\end{equation}
where $N_{\mathrm{pass}}$ denotes the number of travelogues that passed the evaluation and $n$ denotes the total number of sampled travelogues.

The only failed record involved an incorrect day assignment of Gulong Gorge. The source explicitly scheduled the visit on Day~2, whereas the extracted itinerary assigned Gulong Gorge to Day~1 while retaining its associated attractions on Day~2. This day-assignment error was manually corrected before POI database matching.
\section{Experimental Settings}\label{app:experimental-settings}

All experiments were conducted using Python 3.10 and PyTorch 2.6. We divided the dataset into training, validation, and test sets at a ratio of 8:1:1. We used stratified sampling based on trip duration and fixed the random seed at 42. All daily routes from the same trip were assigned to the same set. After preprocessing, the training, validation, and test sets contained 1,231, 149, and 154 daily routes, respectively. All models used the same data split, POI candidate pool, and travel time estimation model.

Both SA-MEIRL and GRU were trained using the Adam optimizer. Table~\ref{tab:hyperparameters} summarizes the main hyperparameters. For SA-MEIRL, we selected the best model based on a composite route score on the validation set. This score accounts for POI F1, sequence edit similarity, angular deviation, path length deviation, and total travel time deviation. For GRU, we selected the best model based on the mean reciprocal rank (MRR) of next-POI predictions on the validation set. Training stopped when validation performance showed no improvement for ten consecutive epochs.

\begin{table}[t]
\caption{Main hyperparameter settings}
\label{tab:hyperparameters}
\centering
\footnotesize
\setlength{\tabcolsep}{3pt}
\renewcommand{\arraystretch}{1.12}
\begin{tabular*}{\columnwidth}{@{\extracolsep{\fill}}llr@{}}
\toprule
Model & Parameter & Value \\
\midrule
SA-MEIRL & POI-preference learning rate & 0.0005 \\
 & Route-organization learning rate & 0.0015 \\
 & Gradient accumulation steps & 8 \\
 & Training candidate pool size & 256 \\
 & Validation candidate pool size & 512 \\
 & Random negative routes & 4 \\
 & Hard negative samples & 2 \\
 & Content-based negative samples & 1 \\
\midrule
GRU & Learning rate & 0.001 \\
 & Embedding dimension & 64 \\
 & Hidden dimension & 96 \\
 & Number of recurrent layers & 1 \\
 & Batch size & 64 \\
 & Dropout rate & 0.1 \\
 & Gradient clipping threshold & 1.0 \\
\bottomrule
\end{tabular*}
\end{table}

To assess model stability, we independently trained SA-MEIRL and GRU using six random seeds (42--47) for the main performance comparison. We report the mean and standard deviation across the six runs. Markov-1, Popularity, and Nearest Neighbor follow deterministic decision rules and were evaluated once. We fixed the random seed at 42 for the ablation study, the comparison of pooled and split training, and the preference interpretation analysis.

\end{document}